\documentclass[11pt,letterpaper]{article}
\usepackage[T1]{fontenc}
\usepackage{lmodern,microtype,amsmath,amssymb,array,booktabs,graphicx}
\usepackage[margin=1in]{geometry}
\usepackage[round,authoryear]{natbib}
\usepackage{tikz}
\usepackage{xurl}
\usepackage[hidelinks]{hyperref}
\usepackage[section]{placeins}
\hypersetup{pdftitle={Observable-Aligned Learning: Estimation Under Distributional and Dynamical Constraints},pdfauthor={Fu Li},pdfsubject={Research preprint}}
\newcommand{\loadrows}[1]{\csname @@input\endcsname #1.tex }
\newcommand{\E}{\mathbb E}
\newcommand{\Var}{\operatorname{Var}}
\newcommand{\dk}{d_{\mathrm K}}

\title{Observable-Aligned Learning: Estimation Under Distributional and Dynamical Constraints}
\author{Fu Li\\Oracle\\\href{mailto:fu.li@oracle.com}{\texttt{fu.li@oracle.com}}}
\date{December 3, 2026}
\begin{document}
\maketitle
\begin{abstract}
In complex systems, paired observations help predict costly responses from inexpensive descriptors. For disordered elastic chains, a scientist might use mean spring stiffness to estimate the fraction whose highest angular frequency is at or above a threshold. Observable-Aligned Learning (OAL) uses a given descriptor to construct a surrogate law on which to evaluate the observable. Generalized OAL compares a finite set of descriptors using historical source and target samples matched by environment, with individual links withheld. The surrogate describes configurations for a threshold probability and ordered paths for a relaxation curve. On red wine quality, descriptor selection improved distribution estimates over both choosing the sign of a fixed descriptor and using target history alone. Target history gave smaller errors in all five rolling tests on bike rentals. In simulated chains, screening for threshold probability gave smaller tail errors than screening for the full distribution. The study established no savings at the required full-distribution accuracy. In a switching process with a matching relaxation mode, covariance screening reduced held-out covariance loss from 0.17118 to 0.03620 relative to marginal screening, while its advantage over target history was inconclusive. At the shifted coordinate, the fixed descriptor beat covariance screening in all 24 replicates.
\end{abstract}
\section{Introduction}\label{sec:intro}
In a complex system, a response $Y$ can be costly to measure or compute even when observations $R$ yield an inexpensive descriptor $X=\phi(R)$. A familiar and often successful approach is to measure $X$ and $Y$ on the same configurations, fit a regression or other predictive model to the pairs, and use its predictions to estimate properties of a new ensemble. Which properties does the model need to retain? For a response with finite variance, the conditional mean gives the best individual prediction under squared error. Configurations with the same descriptor can still have different responses. A model of the conditional distribution can retain this variation, and a correctly specified joint or path model can retain dependence across coordinates or time.

Consider a disordered elastic chain. Its mean spring stiffness is cheap to compute, while its highest angular frequency (rad/s) requires an eigenvalue solve. Suppose one chain's frequency lies exactly at a threshold and a second chain's lies below it. Exchanging the two predictions gets both chains wrong and still gives the correct fraction at or above the threshold, one half.

Now suppose a target alternates between positive and negative signs, starting with a hidden fair sign. All we observe are independent fair signs unrelated to the target. Zero is the best individual prediction under squared error, although it never gives a strictly positive value. Copying the observed signs gets the positive fraction right but loses the alternation. If we know the alternation rule, starting from the first observed sign and reversing it at each step gives both the correct positive fraction and the correct correlation between neighbors. The realized target phase remains hidden.

The fraction and the correlation are both \emph{observables}, quantities we can calculate from a distribution of configurations or paths. Observable-Aligned Learning (OAL) estimates such a quantity from a given descriptor. It generalizes the estimation principle used by \citet{li2010ice}, who mapped the electric field projected along a bond to a stretch frequency in their ice spectroscopy calculation. Generalized OAL asks which accessible descriptor to measure when several are available. In both cases, the practical question is whether that measurement improves the estimate over what the scientist could already infer from historical targets.

\section{Observable-Aligned Estimation}\label{sec:method}
\subsection{Estimating an observable from a given descriptor}\label{sec:given}
Suppose we have fitted a map from stiffness to frequency on historical chains. For a new ensemble, we measure stiffness, apply the map and count the fraction of surrogate frequencies at or above the threshold. A map can also assign several possible frequencies to a given stiffness. In that case each chain contributes its assigned probability of reaching the threshold, and we average those probabilities.

In environment $e$, let $\widehat P_{\phi(R),e}$ be the distribution of the measured descriptor. The fitted map, or kernel, $\widehat K_\phi$ assigns a distribution of outputs to each input. Combining the two gives a surrogate target distribution. Applying the chosen observable $O$ to it gives the estimate
\begin{equation}
 \widehat A_e=O\!\left[\widehat P_{\phi(R),e}\,\widehat K_{\phi}\right].
 \label{eq:estimator}
\end{equation}
For several coordinates, the information needed depends on the observable. Marginal means suffice for a mean sum, while a mean squared distance also depends on how the coordinates vary together within a configuration. For a relaxation curve, the input is an ordered descriptor path and the map must specify how the outputs along it depend on one another. The independent and alternating signs in Section~\ref{sec:intro} agree on their one-time distribution and give different correlations.

One way to fit a scalar map from unlinked ensembles is to match ranks. A high source value can map to a high target value, or to a low one if the orientation is reversed. Either orientation can reproduce the fitted marginal distribution. For a fair binary input, copying the sign, reversing it and drawing a fresh fair sign all give the same histogram. A single histogram therefore leaves open both the individual pairing and the value of measuring that descriptor elsewhere.

\subsection{Choosing what to measure}\label{sec:screen}
Generalized OAL compares a finite menu of descriptors. Physical experience might suggest trying functions of a particular coordinate. A zero-shot proposal draws from a prespecified dictionary without consulting target measurements. Both approaches then use historical targets to fit and compare the candidates. Source and target samples correspond by environment, even when individual measurements cannot be linked.

Fit one map for each candidate, including its orientation, on the fitting environments. Carry that same map into each validation environment and measure its error on the chosen observable. For a threshold, the error is the absolute difference between two probabilities. For each candidate take its largest validation error, then choose the candidate with the smallest of these values, resolving ties by a prespecified order. For example, if a descriptor has the same distribution in two environments, its fixed map gives the same threshold estimate in both. If the two target populations have different threshold fractions, the map must miss at least one. The choice is limited to the proposed menu. Finding a better, affordable measurement outside it remains an open problem.

\subsection{Checking the measurement decision}\label{sec:protocol}
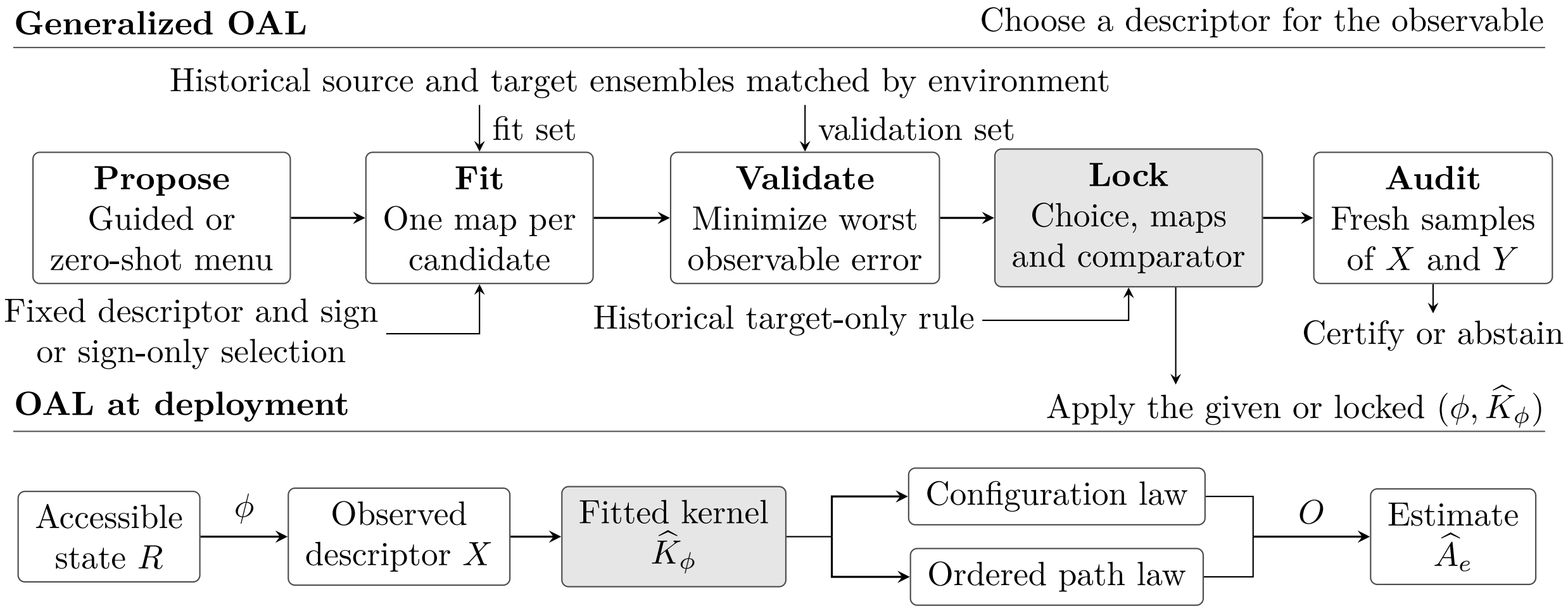
\begin{figure}[htbp]
\centering
\begin{tikzpicture}[
  x=1cm,y=1cm,font=\small,
  box/.style={draw=black!70,rounded corners=2pt,align=center,
              inner xsep=5pt,inner ysep=4pt,fill=white},
  stage box/.style={box,minimum height=1.16cm},
  flow/.style={->,>=stealth,semithick},
  feed/.style={->,>=stealth,thin},
  heading/.style={anchor=west,font=\small\bfseries,inner sep=0pt},
  note/.style={align=center,inner sep=2pt}]
\node[heading] at (0,0) {Generalized OAL};
\node[anchor=east,inner sep=0pt] at (16,0) {Choose a descriptor for the observable};
\draw[black!65] (0,-.26) -- (16,-.26);

\node[note] (hist) at (6.55,-.63) {Historical source and target ensembles matched by environment};
\node[stage box] (propose) at (1.55,-2.04) {\textbf{Propose}\\Guided or\\zero-shot menu};
\node[stage box] (fit) at (4.87,-2.04) {\textbf{Fit}\\One map per\\candidate};
\node[stage box] (val) at (8.27,-2.04) {\textbf{Validate}\\Minimize worst\\observable error};
\node[stage box,fill=black!10] (lock) at (11.65,-2.04) {\textbf{Lock}\\Choice, maps\\and comparator};
\node[stage box] (audit) at (14.83,-2.04) {\textbf{Audit}\\Fresh samples\\of $X$ and $Y$};
\draw[feed] (4.87,-.86) -- node[right,font=\small] {fit set} (fit.north);
\draw[feed] (8.27,-.86) -- node[right,font=\small] {validation set} (val.north);
\draw[flow] (propose) -- (fit);
\draw[flow] (fit) -- (val);
\draw[flow] (val) -- (lock);
\draw[flow] (lock) -- (audit);
\node[note] (controls) at (1.86,-3.25) {Fixed descriptor and sign\\or sign-only selection};
\draw[feed] (controls.east) -| (fit.south);
\node[note] (histonly) at (8.05,-3.11) {Historical target-only rule};
\draw[feed] (histonly.east) -| (lock.south);
\node[note] (decision) at (14.83,-3.27) {Certify or abstain};
\draw[feed] (audit.south) -- (decision.north);

\node[heading] at (0,-4.01) {OAL at deployment};
\node[anchor=east,inner sep=0pt] (deploy) at (16,-4.01) {Apply the given or locked $(\phi,\widehat K_\phi)$};
\coordinate (transfer) at ([xshift=14pt]lock.south);
\draw[feed] (transfer) -- (transfer |- deploy.north);
\draw[black!65] (0,-4.27) -- (16,-4.27);
\node[box] (r) at (1.00,-5.37) {Accessible\\state $R$};
\node[box] (x) at (4.03,-5.37) {Observed\\descriptor $X$};
\node[box,fill=black!10] (k) at (6.90,-5.37) {Fitted kernel\\$\widehat K_\phi$};
\node[box] (state) at (10.9,-4.95) {Configuration law};
\node[box] (path) at (10.9,-5.79) {Ordered path law};
\node[box] (a) at (15.04,-5.37) {Estimate\\$\widehat A_e$};
\draw[flow] (r) -- node[above] {$\phi$} (x);
\draw[flow] (x) -- (k);
\draw (k.east) -- (8.55,-5.37);
\draw[flow] (8.55,-5.37) |- (state.west);
\draw[flow] (8.55,-5.37) |- (path.west);
\draw (state.east) -| (12.95,-5.37);
\draw (path.east) -| (12.95,-5.37);
\draw[flow] (12.95,-5.37) -- node[above] {$O$} (a.west);
\end{tikzpicture}
\caption{Conceptual framework for observable-aligned estimation. Historical selection compares the same fitted map across validation environments. A fresh audit assesses the locked rules. At deployment, the static branch uses the joint coordinates of each sampled configuration when required. The process branch uses ordered measurements and a kernel specifying the joint output law across time. The observable acts on the applicable surrogate law. Fresh deployment references are available only under budgets that specify them.}
\label{fig:framework}
\end{figure}

Figure~\ref{fig:framework} shows where each comparison uses target measurements. Before fitting, specify the observable, the acceptable error, the margin of improvement worth pursuing and the data budget for each rule. Keep a fixed descriptor and orientation as one comparison. Letting only its orientation vary on the same validation data shows what choosing a sign can achieve. Comparing the full menu with that sign-only rule tests what changing the measurement adds. A competitor that uses historical targets and permitted metadata can select and refit under its own declared rules. It supplies a benchmark for deciding whether acquiring the new descriptor is worthwhile.

Lock the choice, fitted rules and competitors before opening the fresh audit or examining targets held out for scoring. The audit asks whether the error stays within a declared tolerance in every audited environment. It also asks whether the rule improves on the historical competitor's worst error by a useful margin when each is judged in its own worst environment. Several candidates can meet the tolerance together, or the samples can be too few to certify any. The evidence applies to the audited environments and depends on how the samples were collected. At deployment count the cost of the permitted inputs, including any fresh references purchased, and keep the targets reserved for scoring separate. Appendix~\ref{app:estimation-details} gives the assumptions and calculations. How can we compare the locked rules fairly when one case calls for a distribution of configurations and the other for an ordered path?

\section{Methodology}\label{sec:methodology}
For a car, we can compare predicted miles per gallon with the measured value for that car. For a fleet, we can compare the two distributions of fuel economy. We used both readings of the archived holdouts for cars, wines and bike rentals. Root mean squared error (RMSE) squares the errors on individual records, averages them and takes the square root. Wasserstein distance ($W_2$) does the same for differences between corresponding quantiles, in the same target units. The Kolmogorov--Smirnov (KS) distance is the largest absolute difference in the fractions at or below any cutoff. Tail error measures the absolute difference in the fractions at or above one specified threshold. Given-source OAL used paired training records to choose whether the map increased or decreased. Paired regression and, for Bike, an autoregression with additional calendar inputs were scored on the same test records.

To isolate the choice of measurement, we also held out entire environments on previously examined panels. Historical source and target samples were grouped by environment with individual links withheld. Observations from the same records can still be dependent. We kept the fitting data and held-out rows fixed. One rule used a prescribed descriptor and sign. A second could choose its sign, and a third could choose both descriptor and sign. These last two rules minimized the largest validation KS across environments. A target-history rule could use all fitting and validation targets for its final distribution. Only the descriptor rules needed new source observations. The held-out targets served only to score the locked choices.

In simulations we could distinguish getting a useful candidate into the menu from selecting it once it was there. A simulated hint favored functions of a nominated coordinate. A target-independent proposal sampled uniformly from the same dictionary. Both used the same historical targets for fitting and selection. In a separate binary experiment, we locked each choice before opening the audit samples. The audit could certify accuracy, an improvement over target history or separation from the other candidates. Exact population probabilities let us check each assertion. Its bounds require independent, identically distributed observations within each audit stream. Repeated observations from a shared block tested that assumption. A change confined to the held-out target tested whether an accurate audit could anticipate a new operating condition.

For the elastic chains, each reference solve gave the highest angular frequency of one chain. We used the same ensembles to test whether choosing a descriptor for the fraction at or above the frequency threshold changed its error relative to choosing one for the whole distribution. Where the budget allowed new solves, we could also count that fraction directly. We compared costs at a common required accuracy and kept the reference chains used for scoring outside the operating budget (Appendix~\ref{app:static-methods-details}).

The switching experiment supplied ordered source paths at the held-out condition. It assessed relaxation from contemporaneous measurements. Forecasting future source paths would require a separate test. We held the paths and maps fixed and changed the selection criterion from histogram agreement to agreement in how fluctuations at two times vary together. In principle we could integrate covariance error over a continuous range of time lags. In the experiment we averaged absolute errors at sampled lags, included a separate variance penalty and divided by target variance to give a dimensionless score. The first implementation stopped before any trial. Its prospectively approved repair ran 96 trials across four groups of 24 (Appendix~\ref{app:path-methods-details}). Shuffling observations within a path preserves every frequency and its count while changing which frequencies occur together at a given lag.

\section{Results and Scientific Applications}\label{sec:results}
\subsection{Case I: Static distributions}\label{sec:static}
Vehicle weight gave a better estimate of the distribution of fuel economy across cars when used with OAL than with ordinary least squares (OLS). On the Auto MPG holdouts, the Wasserstein distance fell from 2.717 MPG for OLS to 1.443 MPG for OAL. Comparing each prediction with its own car reversed the ranking. OLS point predictions had RMSE 4.341 MPG and OAL draws had RMSE 4.615 MPG \citep{quinlan1993auto}.

Red Wine showed the same trade-off for quality scores estimated from alcohol content \citep{cortez2009wine,winePaper}. On the Bike holds, OAL improved both errors over OLS, but an autoregression with richer calendar inputs did better on both \citep{fanaee2013bike,bikePaper}. The full comparisons use the archived splits and paired training observations to orient the OAL map (Appendix~\ref{sec:attrib}).

Would a scientist gain anything by choosing a different measurement? In a separate comparison on whole held-out environments, Generalized OAL could choose among four descriptors. Allowing only the sign to change showed what the original descriptor could achieve with either orientation. Forecasting from historical targets alone showed what could be achieved without measuring a new descriptor. Wine was the only panel where Generalized OAL improved mean KS by more than the prespecified .01 margin against both alternatives (Table~\ref{tab:attrib}). Even there, alcohol alone with its prespecified increasing orientation supplied about 86\% of the full menu's gain over target history. On rolling Bike, widening the menu improved on choosing the sign of temperature alone. Yet historical rental counts gave a better distribution estimate than the selected descriptor on all five holds. These are descriptive comparisons on previously examined panels.

\begin{table}[htbp]
\centering\small
\caption{Mean outer KS, smaller is better. Fixed and sign-only use one descriptor; full is Generalized OAL (pooled). The target column gives the locked reference-only forecast. Annual Bike overlaps rolling Bike.}\label{tab:attrib}
\setlength{\tabcolsep}{4pt}\begin{tabular}{lrrrr}\toprule
Panel (holds)&Fixed&Sign-only&Full&Target\\\midrule
\loadrows{tables/attribution}
\bottomrule
\end{tabular}
\end{table}

In simulations, a hint could help by bringing a useful measurement into consideration. When the target depended on the product of two coordinates, a correct nomination put the product in nine of 40 menus, compared with one of 40 for uniform proposals. Both policies used historical targets for screening and selected the product every time it appeared. A missing product could never be recovered. A misleading hint worsened mean error in the product example. When several expressions gave the same ranks, guidance increased their chance of inclusion but barely changed the error. When the target changed sign at deployment, even correct guidance during development lost to target history (Appendix~\ref{sec:proposals}).

Choosing the best available descriptor also left open how much confidence to place in it. In a binary example with a known best choice, the selector found the winner in every trial, both with fixed maps and with maps fitted to historical data. With small independent samples, the audit could not establish that the winner was accurate, useful and distinct from its rivals. With larger samples it could. An exact copy still prevented separation. Counting repeated observations as independent produced false claims, and a valid audit in one environment did not protect against a change in the target (Appendix~\ref{sec:cert}).

These tests concern a single target variable. For a geometric quantity, even exact agreement for each coordinate can leave the answer undetermined. Imagine two sites that share a dimensionless position, equally likely to be $-1$ or $+1$. Reflecting the second site about zero preserves the distribution of each position. The squared distance between the sites changes from zero to four in every configuration. Estimating a whole structure may also require enforcing physical constraints and respecting rigid-motion symmetries.

For an elastic chain with fixed ends, the masses and springs in one configuration determine its highest undamped angular frequency. The scientist in Section~\ref{sec:intro} wants the fraction of chains with frequency at or above 23.60146 rad/s. With the largest historical budget and no new frequency solves, selecting a descriptor for that fraction reduced mean absolute probability error from .23134 to .09225 compared with selecting for the whole distribution. The improvement still left the error above the .05 tolerance.

When 32 new frequency solves were available, simply counting the chains at or above threshold gave error .00956, compared with .03374 for the guided tail estimate. For the whole distribution, the fixed physical proxy beat guided selection across the budget grid. Guided selection missed the required accuracy throughout, so the study established no end-to-end cost saving at matched accuracy (Appendix~\ref{sec:cost}). Rearranging the chains leaves their frequency histogram and threshold count intact. Rearranging successive measurements along a trajectory changes which fluctuations follow one another, precisely the information needed to estimate relaxation.

\subsection{Case II: Dynamics}\label{sec:dynamics}
On the annual Bike holdout, shuffling the daily OAL estimates left the rental histogram intact but raised the absolute error in the one-day autocorrelation from .170 to .750. The shuffle changed which days appeared next to one another. A time correlation measures how strongly a departure from the mean tends to persist or reverse after a given delay. Following it over several delays gives a relaxation curve. Estimating that curve requires measurements in order.

\paragraph{Vibrational spectroscopy of ice.}
To calculate an OH or OD stretch line in ice, \citet{li2010ice} needed to follow a bond's vibration as its surroundings changed. On physical grounds they chose the electric field at the H or D atom projected along the bond. Using reference frequencies calculated for liquid-water clusters, they matched larger projected fields to lower stretch frequencies by rank. Applying this decreasing map to successive fields from a molecular trajectory gave an ordered series of frequencies.

The histogram tells how often each stretch frequency occurs. The spectrum of the fluctuations reveals how rapidly the frequency varies and which oscillations recur. To obtain an optical line, Li and Skinner also tracked the phase accumulated along each path, weighted the signal by transition dipoles for infrared absorption or polarizabilities for Raman scattering, and included the vibrational lifetime. Their symmetric phase approximation missed a shoulder on the high-frequency side of the line. Appendix~\ref{sec:ice} gives the map, its paired errors and the response assumptions from the author-side account of the 2009 manuscript underlying the publication. The original cluster data and trajectories were unavailable for independent reproduction here.

\paragraph{Relaxation in a switching process.}
Could a choice of descriptor recover the relaxation of frequency fluctuations? We tested this in a model where every candidate visited the same four frequencies equally often in the long run. What varied was how quickly it switched between them. We fitted a frequency map for each descriptor and compared two ways of choosing among the maps on historical data. One scored the frequency histogram. The other scored the covariance curve, which retains both the size of the fluctuations and their decay. At each held-out condition, the selected map operated on newly observed source paths. The target paths were available only for scoring.

\begin{figure}[htbp]\centering
\includegraphics[width=.98\linewidth]{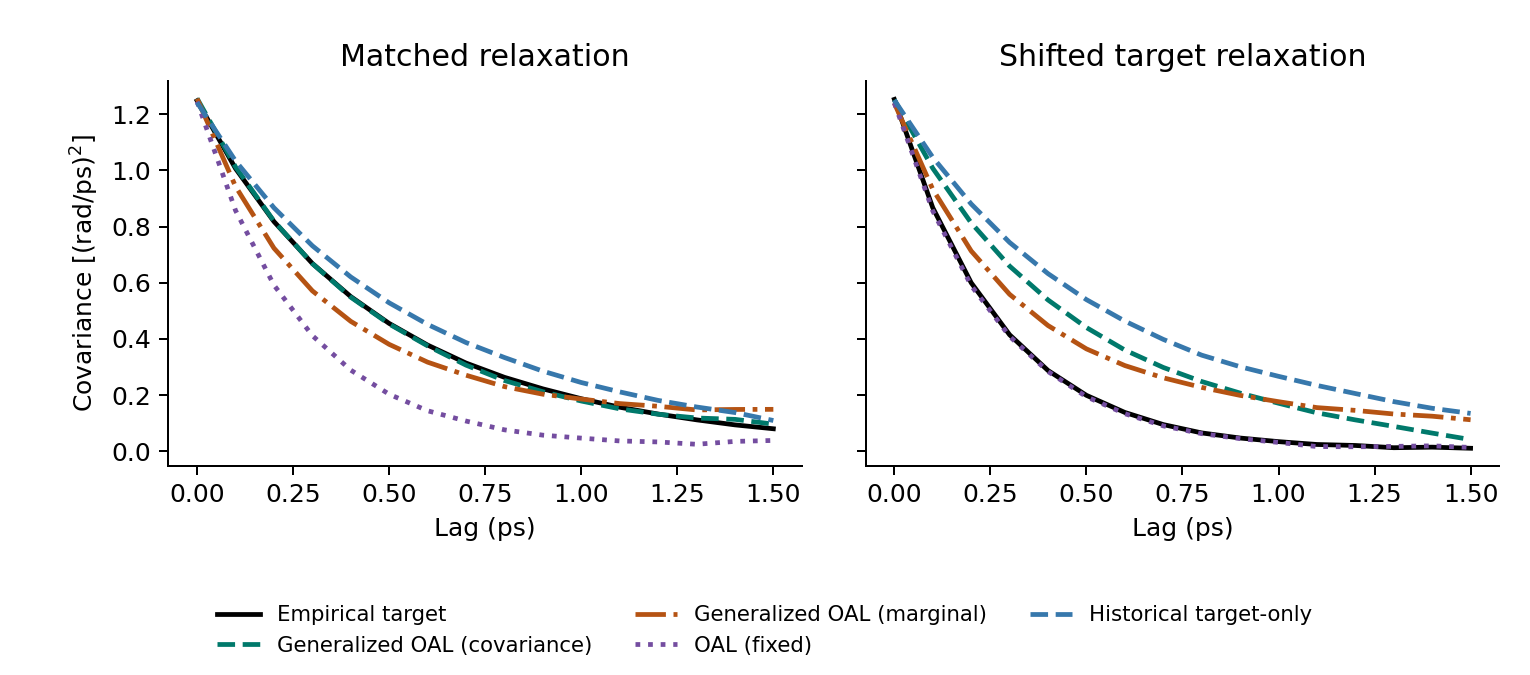}
\caption{Mean outer covariance curves at $u=1.25$ across 24 replicates in the matched (left) and shifted (right) scenarios. The target curve comes from independent empirical target paths. With matched rates, covariance selection tracks the decay. After the target-only rate change the fixed descriptor tracks it more closely. Each panel shows one coordinate; Table~\ref{tab:process} averages both.}\label{fig:process}
\end{figure}

When one candidate had the target's switching rates, choosing by covariance reduced mean held-out covariance loss from .17118 to .03620 relative to histogram screening. Shuffling the selected paths preserved their histogram and variance but spoiled the fit to the decay. The left panel of Fig.~\ref{fig:process} shows how closely the selected curve follows the target at one held-out condition. Using historical targets alone gave mean loss .04356 across the two conditions. The paired comparison left the advantage of acquiring new source paths unresolved.

On the same matched paths, covariance screening also improved estimates of the spectrum and the area under the curve over the measured lags. The phase records how far a vibration advances over a time interval. For a response that depends on this phase, the choice of approximation mattered. In the matched trials, evaluating the response directly favored covariance selection over target history. Treating the accumulated phase as Gaussian for both estimates reversed their ordering against the same direct target response (Appendix~\ref{app:path}). Even identical covariance curves can come from paths with different three-time correlations.

When two descriptors supplied identical paths, the covariance criterion tied them. When the matching mode was missing altogether, target history beat covariance selection in all 24 replicates. The right panel of Fig.~\ref{fig:process} shows a different failure. The candidates kept their original switching rates, but the target changed to the rates of the fixed descriptor. At that coordinate the fixed descriptor beat covariance selection in all 24 replicates. Averaging over both held-out coordinates favored covariance selection over the fixed rule and concealed this local reversal (Appendix~\ref{sec:process-test}). The source measurements could reveal how their own fluctuations relaxed. They could not reveal a change confined to the target. Predicting future relaxation would also require information about future source paths.

\section{Discussion and Related Work}\label{sec:discussion}
What would a scientist lose by using historical targets alone? On Wine, measuring alcohol with its orientation fixed supplied most of the gain over history. Searching other descriptors added a smaller improvement. On rolling Bike, expanding the menu improved on choosing the sign of a fixed descriptor, yet history gave the smaller error on all five holds. History can use the target distributions already measured across conditions without acquiring a new descriptor. Even in the switching experiment, where screening on covariance found the matching relaxation mode, its gain over history was uncertain.

A measurement can suffice for one purpose while leaving another unresolved. Several maps can agree on the fraction of chains at or above a threshold and assign different frequencies to individual chains. For a shared map to reproduce the full target distributions, identical descriptor distributions must give identical target distributions. For a threshold alone, only the corresponding probabilities must agree. Passing that check alone does not establish a fit across all environments. A fresh audit asks how accurately the chosen rule estimates the observable in the conditions sampled. If plausible rules give different answers elsewhere, a target sample from that condition can distinguish them. Measuring the source alone leaves a change confined to the target undetected (Appendix~\ref{app:discussion-details}).

\paragraph{Related work.}\label{sec:related}
Monotone rearrangement underlies scalar quantile transport \citep{brenier1991}. Relative distributions compare populations on a common rank scale \citep{handcock1998}, and quantile calibration uses observations to adjust model distributions \citep{michelangeli2009}. With paired data, distortion--perception theory relates individual squared error to fidelity of the output distribution \citep{freirich2021}. Distribution-on-distribution regression fits a shared map to predict the conditional Fr\'echet mean of the response law \citep{ghodrati2022}. Simultaneous transport asks whether one map or kernel can carry each source distribution to its corresponding target \citep{wang2025sot}. One preprint combines several transported predictor distributions \citep{chen2026multitransport}. Another learns a shared transformation from several sources to one common target \citep{gazdieva2026}. Generalized OAL asks which input is worth measuring for a specified observable when each candidate's map must work across environments.

The available observations shape that choice. SISSO uses paired property labels to identify descriptors \citep{ouyang2018}. Multifidelity methods use pairs of cheap and expensive evaluations to estimate a costly distribution \citep{han2024}. Bag proportions can guide classifier selection \citep{franco2023}, and environmental comparisons can identify causal effects under instrumental-variable assumptions \citep{schur2026}. A descriptor chosen for its physical relevance or its held-out accuracy still needs separate evidence for a causal interpretation. For dynamical measurements, projection onto fewer coordinates can introduce memory \citep{zwanzig,mori}, and adapted process distances account for when information becomes available \citep{backhoff}. Agreement on a relaxation curve can leave three-time correlations undetermined (Appendix~\ref{app:path}).

\section{Conclusion and Outlook}\label{sec:outlook}
When a response is costly, the observable determines which measurements are worth collecting. Measuring both the descriptor and the frequency on each sampled chain lets us check individual predictions and fit a conditional law that can retain frequency variation at a given stiffness. Those pairs can also support a control variate. When only separate ensembles are available, OAL constructs a surrogate law for a given descriptor. Generalized OAL uses corresponding historical environments to compare a finite set of candidate measurements for the observable. Finding an affordable descriptor beyond that set remains an open problem.

Protein structure suggests candidate measurements for a dynamical test. AlphaFold predicted three-dimensional structures accurately in CASP14 \citep{jumper}. In tests of folding intermediates, \citet{outeiral} found discrepancies between structures produced along prediction runs and hydrogen-exchange evidence about which regions had formed. Molecular dynamics and Markov state models already address kinetics. A coarse-grained model can reproduce slow correlations while distorting first-passage times \citep{suarez}, and VAMPnets learn kinetic representations from time-lagged coordinates \citep{mardt2018}.

We performed no protein experiments. One prospective test would compare a contact distance and a dihedral angle for estimating the equilibrium autocovariance of a folded-state indicator over specified lags. Ordered reference trajectories across solution conditions would supply the folded-state labels. At a held-out condition, independent reference trajectories would show whether measuring the selected coordinate over time improves on target history. An ensemble prepared out of equilibrium may require state-resolved or two-time measurements. Testing first passage would require timed arrivals from a declared starting ensemble to a defined destination.

For the chain scientist, selecting a descriptor for the threshold fraction reduced error but still missed the tolerance without new frequency solves. With 32 fresh solves, direct counting was more accurate than the guided tail estimate. For the full distribution, the study established no savings at the required accuracy. If the budget permits another reference sample, choose a stiffness regime where plausible maps disagree on the fraction and count the chains whose highest frequency is at or above the threshold. If the available measurements cannot establish the required accuracy, leave that claim open.
\section*{Data, computational checks and AI assistance}
The companion includes the cited UCI inputs, splits, seeds, forecasts and measured costs. Replay covered 14 recorded-data folds, 280 proposal trials, 1,300 binary trials, 11,760 physical forecasts and 96 switching-process trials. An independent calculation regenerated 1,728 trajectory arrays and checked 69,120 assessment errors. The earlier given-source table uses archived summaries. Physical timings depend on hardware, solver and clock resolution.

Generative AI assisted with the scientific questions, literature searches, mathematical exposition, experimental design and implementation, numerical checks, interpretation, writing and preparation of the replay package. The estimators and simulators use no language-model inference. Verification included source checks, exact finite examples and forecast reconstruction. Substantive author verification of the disclosure and final claims remains pending.

\clearpage
\phantomsection\label{start:refs}
\bibliographystyle{plainnat}
\bibliography{references}
\clearpage
\appendix
\section{Couplings, certification and transfer}\label{app:proof}
\subsection{What one fitted distribution determines}

Take an auxiliary $V_0$ uniform on $(0,1)$ and write $X_0=Q_X(V_0)$ with $Q_X(u)=\inf\{x:F_X(x)\ge u\}$. By construction $\Pr(X_0\le x)=F_X(x)$. Given $X_0=x$ at an atom, $V_0$ is uniform on $(F_X(x^-),F_X(x)]$. Off the jumps, the rank is determined almost surely by $F_X(X_0)$. Resampling the conditional rank therefore recovers the uniform law. Reflection about $1/2$ preserves that law. Finally $\Pr(Q_Y(V)\le y)=\Pr(V\le F_Y(y))=F_Y(y)$. These steps prove the marginal assertion for discrete, continuous and mixed laws. For continuous strictly increasing CDFs the decreasing construction reads $1-F_Y(T(x))=F_X(x)$.

An empirical signed map has a definite prediction even at a tied reading. If its input rank interval is $(l,u]$ of positive length, the mass assigned to target atom $y$ is the overlap of $(l,u]$ with $(\widehat F_Y(y^-),\widehat F_Y(y)]$, divided by $u-l$. Reflect the input interval for the decreasing map. At zero width, use the smallest target value whose CDF reaches the rank, with empirical endpoints clamped to the target extrema. Integrating these probabilities separates statistical error from extra variance due to simulating a finite number of draws. Clamping also means the map cannot extrapolate beyond the fitted target support.

The map chooses a coupling. Consider hypothetical paired Gaussian measurements $Y=\beta X+\epsilon$, with $X$ centered of variance $s^2>0$ and independent centered Gaussian residual of variance $v>0$. For $\beta>0$, least squares gives $\beta X$, while the increasing population map gives $aX$ with $a=\sqrt{\beta^2+v/s^2}$. The latter reproduces the entire marginal variance. Its paired risk exceeds the optimal risk $v$ by $(a-\beta)^2s^2$. Both outputs have the same Pearson correlation with $Y$ because they differ only by a positive scale. Even in this favorable setting, correlation, paired risk and distribution error answer different questions. In physical units the excess risk is in squared target units; a CDF discrepancy is dimensionless.

A kernel $K(x,dy)=P_Y(dy)$ can even ignore its input. For a known deterministic increasing coupling and strictly increasing continuous marginals, by contrast, $Y=Q_Y(F_X(X))$ almost surely. The freedom to choose the coupling underlies the binary counterexample in Section~\ref{sec:given}.
\subsection{Conditional uncertainty for a locked menu}
Condition on the fitted maps, realized menu and baseline. For a monotone scalar kernel the probability of a sublevel output, averaged over its internal randomization, is a bounded monotone function of the input. Integrating its level sets bounds the change in that probability by input KS. For fresh IID samples within each of \(M\) distinct audit streams, a DKW union bound \citep{massart1990} gives stream radius \(h_s=\sqrt{\log(2M/\delta)/(2n_s)}\). An output--target score uses the sum of its source and target radii; a known reference-only forecast uses the target radius alone. Form simultaneous intervals \([\ell_c,u_c]\) for the worst score. These conditional bounds concern fixed fitted maps. Population-anchor comparisons also require fitting-error and overlap control.

The nonexcluded set contains \(c\) with \(\ell_c\le\min_d u_d\). Adequacy requires \(u_c\le\tau\); separation requires \(u_c<\min_{d\ne c}\ell_d\); usefulness above margin \(m\) requires \(\ell_0-u_c>m\). Joint declarations require all three. For equal score radius \(r\), a true gap larger than \(2r\) suffices for empirical recovery and larger than \(4r\) for separated intervals on the coverage event. A cheapest adequate choice is meaningful only within the admissible menu at its declared costs. Bounded probe expectations admit analogous simultaneous bounded-mean bounds. KS alone gives no error bound for an unbounded moment.
\subsection{Derivation and interpretation of the simultaneous bounds}

Fix the information used to construct the rules. Let $A$ and $A'$ be two possible scalar source laws and set $h_y(x)=K(x,(-\infty,y])$. For a stochastically monotone kernel, every strict superlevel set of $h_y$ is a half-line, the empty set or the whole line. The layer-cake representation gives
\[
 |(AK)((-\infty,y])-(A'K)((-\infty,y])|
 \le \int_0^1 |A\{h_y>v\}-A'\{h_y>v\}|\,dv
 \le \dk(A,A').
\]
Open endpoints follow from CDF left limits. Taking the supremum over $y$ proves contraction in KS. A signed rank map qualifies in either orientation. Arbitrary kernels can have nonmonotone level sets, for which this KS argument fails.

For a CDF estimated from $n_s$ conditional IID observations, the two-sided Dvoretzky--Kiefer--Wolfowitz inequality bounds the probability of an error above $h_s$ by $2\exp(-2n_sh_s^2)$. Allocate failure probabilities across distinct stream events before looking at the data. Both signs of the same descriptor can share its CDF event; distinct descriptors evaluated on the same states need their respective events. Dependence \emph{between} stream events is allowed by the union bound. Dependence within a purported IID stream requires a different sampling argument.

Writing $\widehat s_{ce}=\dk(\widehat A_{ce}K_c,\widehat P_{Y,e})$, contraction and the triangle inequality give $|\widehat s_{ce}-s_{ce}|\le h_{ce}+h_{Ye}=:r_{ce}$. Truncate each KS interval to $[0,1]$ and take the maximum of lower endpoints and the maximum of upper endpoints over environments. These operations bound the corresponding worst score even when the worst environments differ. The baseline-relative advantage lies in
\[
 [\ell_0-u_c,\;u_0-\ell_c].
\]
A candidate outside the nonexcluded set cannot minimize true worst error on the coverage event. A candidate inside it may still be inaccurate in absolute terms. If every candidate misses the absolute tolerance, the least inaccurate can win decisively and the procedure still abstains from an adequacy declaration.

For a bounded probe one may instead audit the means of $K_c g(X)$ and $g(Y)$ directly. Each mean has a Hoeffding radius equal to its certified range length times $\sqrt{\log(2/\delta_s)/(2n_s)}$. This argument admits nonmonotone kernels but requires counting the distinct functions actually measured. A common known support and normalization make these bounds interpretable. Without a range condition, placing mass $1/j$ at $j^2$ and the rest at zero produces KS distance $1/j$ from a point mass at zero, but mean difference $j$.

For equal score radii $r$, the empirical winner equals the unique population winner if its population advantage over every rival exceeds $2r$. To establish strict ordering through disjoint reported intervals one needs the stronger sufficient margin $4r$, since each empirical center may already differ from truth by $r$. These are sufficient conditions; particular samples can yield separation sooner. The certificate concerns the realized fitted maps. Comparing them with ideal population-fit anchors introduces additional CDF estimation error at fit time; a bound on how strongly deployment can overweight rare anchor states is then needed.
\subsection{Which target queries are identified?}
A shared kernel cannot enlarge total variation. For target and source separations \(d_Y,d_X\) between two environments, its maximum TV error is at least \((d_Y-d_X)_+/2\) by contraction and triangle inequality. This necessary obstruction is an application of statistical experiment comparison \citep{blackwell1953,lecam1992}. It can miss incompatibility among three environments. A finite-law calculation can instead identify a particular query even when the kernel is ambiguous. For a common-weight mixture of scored environments and a monotone fixed kernel, outer KS is bounded by the worst component KS plus the source and target deviations from their respective mixtures. Unobserved target deviation remains a genuine deployment uncertainty.

For known finite environment-by-support law matrices \(A,B\), let \(\mathcal K=\{K:K\ge0,K\mathbf1=\mathbf1,AK=B\}\). Assume one such kernel applies to the new source row \(a_*\). For a scalar probe with vector of support values \(g\), its sharp identified interval is
\begin{equation}
 [\min_{K\in\mathcal K}a_*Kg,\ \max_{K\in\mathcal K}a_*Kg].\label{eq:lp}
\end{equation}
A nonempty feasible set is compact and convex. Each feasible kernel constructs joint laws by multiplying each row's source masses by its transition probabilities. Interpolating between the minimizer and maximizer attains every intermediate value. Contradictory targets for duplicate source rows can make the set empty. If \(a_*=\lambda^\top A\), the answer is \(\lambda^\top Bg\). With a strictly positive feasible kernel and nonconstant \(g\) the converse holds: outside the row space choose \(v\in\ker A\) with \(a_*v\ne0\), and \(w\) with \(w^\top\mathbf1=0,w^\top g\ne0\). Small perturbations \(K\pm t v w^\top\) remain feasible and separate the query. A boundary solution can identify a query without the row-space condition.

For rows \((1,1,0)/2,(0,1,1)/2\) and binary target success probabilities \(1/4,1/2\), all feasible success columns are \(k=(1/2-t,t,1-t)\), \(0\le t\le1/2\). At \(a_*=(1,1,1)/3\), the success probability ranges from \(1/3\) to \(1/2\); at \(a_*=(1,2,1)/4\) it is exactly \(3/8\). Both answers use the same ambiguous family. Estimated environment laws would require simultaneous relaxation and could give wider outer bounds.

For two environments, TV contraction and a triangle through the generated laws yield \(d_Y\le2r+d_X\) for worst TV error \(r\). For source success probabilities \(1/4,3/4\) and targets \(0,1\), the identity achieves \(r=1/4\); with identical fair sources the optimum is \(1/2\). For three source probabilities \(0,1,1/2\) and targets \(1/4,3/4,1/4\) all pairwise bounds vanish. Matching the first two within \(r\) forces the third prediction within \(r\) of \(1/2\), hence \(r\ge1/8\). Kernel probabilities \(1/8,5/8\) attain equality. These results concern population TV; continuous empirical KS is a different quantity.
\subsection{Transfer between environment mixtures}

Suppose $A_e,B_e$ are the source and target laws in the scored environments. Let $A_*,B_*$ denote a new pair and let $\alpha_e\ge0$, $\sum_e\alpha_e=1$ be common mixture weights. Write $\eta_X=\dk(A_*,\sum\alpha_e A_e)$ and $\eta_Y=\dk(B_*,\sum\alpha_e B_e)$. For a fixed monotone kernel,
\begin{equation}
 \dk(A_*K,B_*)\le\eta_X+\sum_e\alpha_e\dk(A_eK,B_e)+\eta_Y .
 \label{eq:mixture}
\end{equation}
Insert the two mixtures into the triangle inequality. The first term is bounded by KS contraction, the middle by linearity of pushforwards and convexity of the CDF norm, and the last is the target-side deviation. Common weights matter. If the new source is a perfect mixture while its target mechanism changes, source data alone reveal nothing about $\eta_Y$. Equally good historical descriptions can lead to different deployment errors. The reversal experiments in the main text expose this distinction with observable outcomes.

Identification in Eq.~\eqref{eq:lp} and certification answer different questions. Identification assumes the historical laws known and asks how much distinct shared kernels can disagree. Certification asks how accurately sampled data constrain the score of a specified rule. More rows within one regime narrow sampling error. They cannot resolve an ambiguity shared by its population laws. A new environment is informative when candidates that agree in old environments predict different responses there and a reference sample can discriminate between them.

\subsection{Paired risk, quantile maps and validation scores}\label{app:estimation-details}

\paragraph{Prediction and the two illustrative observables.}
For a square-integrable response $Y$ and predictor $g(R)$, put $m(R)=\E[Y\mid R]$. In the decomposition $Y-g(R)=(Y-m(R))+(m(R)-g(R))$, the first term has conditional mean zero given $R$ and the second is fixed given $R$. Squaring and taking expectations gives
\begin{equation}
\E(Y-g(R))^2=\E\Var(Y\mid R)+\E(m(R)-g(R))^2 .
\label{eq:pair}
\end{equation}
The unrestricted minimizer is $m$ up to almost-sure equality. Risk is measured in squared target units. Ordinary least squares restricts $g$ to a linear model. The variance of $m(R)$ falls short of the variance of $Y$ by $\E\Var(Y\mid R)$. For the chain observable, the inclusive fraction in environment $e$ is $O[P_{Y,e}]=P_{Y,e}(Y\ge b)=1-F_{Y,e}(b^-)$, where the CDF left limit $F_{Y,e}(b^-)=P_{Y,e}(Y<b)$. Thus a chain exactly at $b$ contributes to the fraction.

For the dimensionless sign example, write $Y_t=(-1)^t S$ with $S$ a hidden fair sign. A time shift permutes two equally likely phases, so the target is stationary. The observed signs $X_t$ are mutually independent and independent of $S$. At a fixed time the conditional mean is zero. For each rule, consider its paired squared risk, its probability of a strictly positive output, and its centered lag-one covariance, in that order. The zero rule gives $(1,0,0)$ because $Y_t^2=1$. Copying $X_t$ gives $(2,1/2,0)$, since the output and target have unit second moments and zero cross-moment, and consecutive inputs have zero expected product. With the known alternation rule, $(-1)^t X_0$ gives $(2,1/2,-1)$. Its cross-moment with the target is still zero, but its adjacent outputs have zero means and product $-1$. This calculation uses strict positivity, including for the zero rule.

\paragraph{Fitting a signed scalar map.}
Write $F_X$ for the source CDF, $Q_Y$ for the generalized inverse target CDF and $U$ for an independent uniform draw on $(0,1)$. The increasing and decreasing constructions are
\begin{align}
V&=F_X(X^-)+U\{F_X(X)-F_X(X^-)\},\nonumber\\
\widehat Y_+&=Q_Y(V),\qquad \widehat Y_-=Q_Y(1-V), \label{eq:map}
\end{align}
Randomizing the rank uniformly within each CDF jump makes $V$ uniform under the population source law. Reflection preserves uniformity, so both outputs have the target marginal. An empirical map uses the historical CDFs and their fitted endpoints. It may use one anchor environment or pool fit environments with equal weight. \hyperlink{subsection.A.1}{Appendix~\ref*{app:proof}.1} gives the proof, the probabilities at tied readings and the endpoint convention.

For the three fair-sign couplings in Section~\ref{sec:given}, the conditional means given $X$ are respectively $X$, $-X$ and zero. These joint predictions differ at identical marginals. A known deterministic increasing coupling with continuous strictly increasing CDFs instead gives $Y=Q_Y(F_X(X))$ almost surely. Scientific knowledge of the coupling or linked observations can therefore supply information beyond the marginals.

\paragraph{Comparing candidate maps.}
Let $c$ specify a descriptor, its orientation when applicable, and its fitted kernel $K_c$. An experience-guided proposal $\pi(\phi\mid H)$ can use a recorded scientific hint $H$. A zero-shot proposal $\pi_0$ is target-independent. Both use the corresponding historical target ensembles after proposal. For a finite nonempty set of populations $D$ and discrepancy $d_O$, write
\begin{align}
S_D(c)&=\max_{e\in D}d_O\!\left(O[P_{\phi(R),e}K_c],O[P_{Y,e}]\right),\nonumber\\
U_D(c)&=S_D(0)-S_D(c). \label{eq:score}
\end{align}
Rule $0$ is the locked historical target-only competitor. For the inclusive threshold, $d_O$ is absolute probability error. For a whole scalar distribution it can be the Kolmogorov--Smirnov (KS) distance, the largest absolute CDF difference. Both discrepancies are dimensionless. Validation selects the first candidate in the declared order attaining the minimum of the empirical worst-environment scores. The population gain $U_D(c)$ subtracts two worst errors whose maximizing environments can differ. Averaging paired differences on held-out deployments gives mean improvement over those deployments.

\begin{center}\small
\begin{tabular}{@{}>{\raggedright\arraybackslash}p{.20\linewidth}>{\raggedright\arraybackslash}p{.36\linewidth}>{\raggedright\arraybackslash}p{.37\linewidth}@{}}\toprule
Estimator & Information supplied & Quantity evaluated \\\midrule
Paired squared loss & Linked states and targets & Conditional mean of an individual response \\
OAL & Given descriptor, map orientation if needed, source and target ensembles & Observable under the fitted surrogate law \\
Generalized OAL & Candidate descriptors, ensembles matched by environment, target history & Worst observable error and gain over target history \\\bottomrule
\end{tabular}
\end{center}

A necessary check on a common kernel uses population total variation (TV). Let $d_X$ and $d_Y$ be the source and target separations across two environments. A kernel contracts the source separation. If each surrogate is within TV distance $r$ of its target, the triangle inequality gives $d_Y\le r+d_X+r$, hence $r\ge(d_Y-d_X)_+/2$. This applies comparison of statistical experiments \citep{blackwell1953,lecam1992}. In \hyperlink{subsection.A.4}{Appendix~\ref*{app:proof}.4} the three-environment example has vanishing pairwise bounds but a best achievable TV error of $1/8$. That subsection also gives the sharp range for a query when multiple kernels fit. \hyperlink{subsection.A.5}{Appendix~\ref*{app:proof}.5} treats transfer under a common mixture and the remaining uncertainty from an unobserved target shift.

\paragraph{Interpreting a fresh audit.}
Condition on the realized menu, fitted maps, selection and historical competitor. For a scalar monotone kernel and a KS audit, let $M$ count distinct fresh CDF streams and let stream $s$ contain $n_s$ conditionally IID observations. A one-sample DKW bound \citep{massart1990} with a union bound gives simultaneous CDF radii $h_s=\sqrt{\log(2M/\delta)/(2n_s)}$ at confidence $1-\delta$. Each fitted-map discrepancy uses the sum of its source and target radii. An exactly known baseline forecast needs only the target radius. Maximize lower and upper cell endpoints separately across environments to obtain worst-error intervals $[\ell_c,u_c]$. \hyperlink{subsection.A.2}{Appendix~\ref*{app:proof}.2}--\hyperlink{subsection.A.3}{\ref*{app:proof}.3} gives the contraction and interval derivation. Overlapping recorded folds and serial rows are assessed descriptively here.

Within the menu, $\ell_c\le\min_j u_j$ leaves $c$ compatible with optimality. Absolute adequacy requires $u_c\le\tau$ for declared tolerance $\tau$. Usefulness over target history requires $\ell_0-u_c>m$ for declared gain margin $m$, and strict separation requires $u_c<\min_{j\ne c}\ell_j$. Report the individual tests even when the audit cannot certify all three. A lowest-cost certified adequate rule is defined within the budget-feasible menu, given the costs of acquisition, fitting, audit and deployment over the specified horizon. Report uncertain costs as measurements.

\subsection{Identification and transfer of an observable}\label{app:discussion-details}
A scalar marginal fit leaves the pairing undetermined unless additional information fixes the coupling. For example, if the coupling is known to be deterministic and increasing and both marginal CDFs are continuous and strictly increasing on their supports, matching equal ranks recovers the target almost surely (Appendix~\ref{app:proof}). Across environments, the contraction of total variation under a common kernel gives a necessary test of compatibility. Even when every pair passes that test, the collection can be incompatible \citep{blackwell1953,lecam1992}.

To see what is identified when several kernels fit, take the known finite source and target law matrices $A,B$ of Eq.~\eqref{eq:lp}. Suppose at least one row-stochastic kernel satisfies $AK=B$ and some such kernel applies in the new environment. The attainable expectations of a probe $g$ at source row $a_*$ range from the minimum to the maximum of $a_*Kg$ over those kernels. In the binary example the success column is $(1/2-t,t,1-t)$ for $0\le t\le1/2$. With the three source states equally likely the success probability is $1/2-t/3$, giving the sharp interval $[1/3,1/2]$. With weights $(1,2,1)/4$ the terms in $t$ cancel, leaving $3/8$ for every feasible kernel. Only the first query requires further information. These endpoints assume known laws. With sampled laws, the audit in Section~\ref{sec:protocol} instead bounds the worst KS error of locked monotone scalar maps on the audited environments, assuming conditionally IID observations within each fresh stream. Adequacy can be certified while separation from a rival or a useful gain over history remains unresolved.

For a fixed monotone scalar kernel, Eq.~\eqref{eq:mixture} bounds the new KS error by the weighted historical errors plus two departures, $\eta_X$ and $\eta_Y$. Each is the KS distance from the new law to the mixture of the corresponding historical laws, with the same weights on both sides. New source measurements can estimate $\eta_X$ for specified weights. Bounding $\eta_Y$ requires target-side evidence or an assumption about transfer. In the switching comparison the source paths were observed at the held-out condition. Estimating future relaxation at an earlier forecast origin would also require a forecast of the source path law.

\section{Static comparisons: access, controls and uncertainty}\label{app:static}
\subsection{Given-source and whole-environment splits}\label{app:access}
The source records comprise 398 cars in Auto MPG, 1,599 red wines in Wine Quality and 731 days in Bike Sharing \citep{quinlan1993auto,cortez2009wine,fanaee2013bike}. \citet{winePaper} studied wine quality using physicochemical measurements. \citet{bikePaper} used the bike records to study event labeling. We use their measurements here to evaluate forecasts of ensemble quantities.

\paragraph{Given-source estimates.} Table~\ref{tab:original} uses archived split summaries. The given sources were weight, alcohol and temperature, with orientation from paired training covariance. Auto used 50 overlapping random splits with 318 training rows. Wine used 50 splits keeping identical full rows together. The annual Bike comparison trained on 2011 and tested on 2012. Each of four 90-day rolling tests used the preceding 365 days. Paired RMSE compares each predicted value with the target on the same row. For a stochastic rule, the reported split score averages the RMSE over 20 draws. For target laws with finite second moments, $W_2(P,Q)=[\int_0^1 |Q_P(u)-Q_Q(u)|^2\,du]^{1/2}$ compares the quantiles of the two laws. Both errors have target units.

\paragraph{Whole-environment holds.} The 14 selections in Table~\ref{tab:attrib} use different splits. Auto held out four model-year blocks (cutoffs 1972, 1975, 1978) and Wine four sulphates strata (.55, .65, .77). For each hold one of the remaining groups served as validation by cyclic assignment and the other two supplied the fit. Wine duplicates stayed together. For each of five Bike test quarters, the immediately preceding quarter supplied validation and all earlier quarters supplied the fit. The annual Bike hold used the final quarter of 2011 for validation. Its four quarterly readouts reused the annual choice. Annual and rolling holds share days, and the weather inputs were retrospective.

Auto's menu contained weight, displacement, acceleration and cylinders. Wine's contained alcohol, volatile acidity, density and pH. Bike's contained temperature, humidity, windspeed and working day. Grouping variables and Bike rental-count components were excluded. The prespecified rules used decreasing weight, increasing alcohol and increasing temperature. Within each fit family, expanding from one signed descriptor to both orientations and then all eight signed descriptors preserves the fit groups, target access, validation criterion and held-out rows. The fixed rule spends no validation targets on selection. OLS and conditional nearest neighbors use historical pairs.

\paragraph{Historical target access.} The target-only rule could choose equal pooling, the latest law or recency weighting with a half-life of one or two ordered groups. After selection it could use all fit and validation targets to estimate its final law. All four eligible forecasts tied on the inner criterion in all ten ordered holds, so the prespecified priority selected equal pooling. Only equal pooling was eligible for unordered Wine. In hindsight the two-group half-life gave lower mean KS on rolling Bike (.39919 versus the locked .46688). Using the outer scores to choose the half-life would require the held-out targets. Fit-only pooling uses fewer targets than the all-development baseline.

\begin{table}[htbp]\centering
\caption{Mean outer KS on common environments. Menus fix descriptor and sign, select sign, or select both. Joint ordinal projects to observed Wine score levels before selection.}\label{tab:families}
\begin{tabular}{llrrrr}\toprule Fit & Menu & Auto & Wine & Rolling Bike & Annual Bike\\\midrule
\loadrows{tables/families}\bottomrule\end{tabular}
\end{table}
Table~\ref{tab:families} holds the outer rows fixed and varies how a shared map is fitted. The joint squared-Wasserstein fit is a deterministic step function and can predict fractional Wine scores. Its full-menu KS was .31780. Projecting to observed fitting scores before validation lowered that value to .12591, but selecting only the sign in the projected family did better (.12374). The finite-grid worst-KS fit preserves the training score support and integrates ties, as does the pooled quantile fit. Their full-menu KS values were .08652 and .08215. Changing the fitting objective here can also change the support and the admissible forecasts.

\subsection{Proposal coverage and sampling budgets}
The bank contains $8+3\binom82=92$ functions, or 91 when the generating product is removed. Each policy samples without replacement. A correct hint nominates a generating coordinate or both operands, a partial hint one operand or a correlated proxy, and a misleading hint a decoy. Hint labels in the null regime are nominal. For each of fit, validation, audit and outer evaluation, two environments each supplied independent source and target samples of 1,024 per stream, or 2,048 targets per role per replicate. Both policies used these same samples. Each equal-count menu supplied 16 signed fits. Seven regimes with 40 independent replicates apiece gave 280 trials.

On the product, partial guidance included the product in 11/40 menus and recovered it on every inclusion. Correct guidance beat uniform sampling in 26 paired comparisons, tied once and lost 13. Its mean KS of .14492 also compares with .19059 for target history, .19646 for the fixed coordinate and .19912 for sign selection. A misleading product hint had mean gain $-.00455$ over uniform. In the scalar mixture the correct hint included the generating descriptor ten times and recovered it eight times. Its +.01132 mean gain had an interval spanning zero. In the duplicate regime the first coordinate, its copy and their sum have identical increasing ranks. Correct guidance recovered a member of this class on 14 of 15 inclusions, uniform sampling on eight of nine. Removing the product made exact structural recovery impossible, although other functions could approximate its law. In the null regime no full-bank candidate attained empirical worst outer KS .10. Outer-oracle comparisons in these continuous examples use empirical errors. Their population coverage is unknown.

Matching candidate counts, operations and CPU tariffs gives three different comparisons. The operations cap admitted five to eight functions, and in tilt it reduced the correct-hint gain from .01001 to .00994. The CPU tariff admitted eight guided versus seven uniform candidates on all 840 pairs. Realized elapsed times can differ even at matched tariffs. The 21 equal-count comparisons share uniform forecasts across hints. All 63 budget comparisons reuse those 280 trials. Figure~\ref{fig:proposals} shows pointwise intervals from the 40 within-replicate differences in each cell, using the paired standard error and $t_{.975,39}$. The audit found a useful selected rule in 1,260 of 5,040 strategy records, despite finding no certified adequate member at tolerance .10 in any record.

\begin{table}[htbp]\centering
\caption{Mean outer KS at the equal-count proposal budget. The first column of scores uses a single, prespecified increasing coordinate. The other two use Generalized OAL with the indicated proposal policy and the same validation rule. The hint is nominal in the null regime and refers to development conditions under reversal.}\label{tab:proposals}
\begin{tabular}{lrrr}\toprule Regime & Fixed coordinate & Uniform & Correct hint\\\midrule
Product & 0.19646 & 0.18442 & 0.14492 \\
Scalar mixture & 0.05275 & 0.09686 & 0.08555 \\
Tilt & 0.05061 & 0.07017 & 0.06016 \\
Equivalent expressions & 0.04622 & 0.06909 & 0.06901 \\
Product removed & 0.19587 & 0.18749 & 0.18660 \\
Null & 0.49834 & 0.49744 & 0.50103 \\
Reversal & 0.44885 & 0.38270 & 0.39901 \\
\bottomrule\end{tabular}
\end{table}

\subsection{Oracle checks and decision counts}
The binary experiment compared a fixed signed identity family and a family fitted to an empirical anchor. Conditioning on each realized map gives exact binary transition probabilities and hence an oracle score for each candidate. At the primary anchor the useful source and target are fair. Across the two validation environments their success probabilities move together to $1/2\pm .20$, while two decoys remain fair. The target-only forecast stays at $1/2$. Fit, selection, audit and outer samples are separate. Both families share samples within each trial.

The audit in Section~\ref{sec:protocol} conditions on the locked rules and requires IID observations within each fresh stream. For $M$ distinct streams of size $n$ and $\delta=.05$, the candidate radius is $2h$ and the known baseline radius is $h$, where $h=\sqrt{\log(2M/.05)/(2n)}$. The primary fixture has $M=8$, tolerance .20 and usefulness margin .01. At $n=1{,}024$ the fixed and fitted families certified adequacy in 100 and 99 trials, usefulness in 84 and 65, and separation in zero and one. At a .20 gap, 4,615 observations per stream suffice for separation on simultaneous coverage. Both families declared jointly at 4,096 in all observed trials. Table~\ref{tab:cert} gives the counts at all four primary sizes and for every other cell.

\begin{table}[htbp]\centering\small
\caption{All binary cells. Fixed/fitted entries count trials out of 100 for two maps sharing samples. Any false counts trials with a false assertion anywhere in a family's menu. The block row deliberately uses an invalid IID radius.}\label{tab:cert}
\begin{tabular}{lrrrccccc}\toprule Cell & \(n\)&\(M\)&\(2h\)&Adequate&Separated&Useful&Joint&Any false\\\midrule
\loadrows{tables/certification}\bottomrule\end{tabular}
\end{table}
Both absence conditions gave empty certified adequate sets in every trial. With an exact copy two signed rules remained compatible with optimality. Both families certified usefulness in 100/100 trials and separation in none. The null retained all six signed rules. Under outer reversal both families certified all three criteria on the audit environments in 100/100 trials, yet their outer mean population KS values (.20000 fixed, .20489 fitted) exceeded the target-only value (.10000).

Pooling decisions across both menus within a trial, each of the 11 eligible IID cells had zero false assertions in 100 trials (one-sided exact 95\% upper bound .02951 per cell). A false fraction conditional on declaring is undefined in a cell with zero declarations. Under block dependence the two menus jointly covered all scores in 0/100 trials. At least one assertion was false in 39/99 declaring trials (39/100 overall), although all selected joint declarations were correct. The historical archive separately records 220 anchor and 220 pooled abstentions from joint tolerance and separation, and 28 descriptive choices on recorded data.

\subsection{Physical and synthetic observable controls}

\paragraph{Chains and budgets.} Positive heterogeneous masses are joined by nearest-neighbor springs with fixed boundaries. Small dense checks and an independent banded solve validate the selected-index tridiagonal reference. Frequencies are normalized by $2\sqrt{k_{\max}/m_{\min}}=31.468617$ rad/s. The fixed proxy takes the square root of the largest two-site alternating Rayleigh quotient along the mass-normalized chain, scaled by the frequency bound. The guided rule draws eight functions from a bank of 92 built from eight cheap primitives, weighting functions containing this proxy fourfold. A draw can omit the proxy itself.

Each budget combines 64, 256 or 1,024 cheap states with 16 or 64 historical references per development group. Fitted and audited rules pay for six target groups. Soft and stiff chains supply the fit, mild and warm chains the selection, and fresh mild and warm draws the audit. For the two held-out environments, new target access is $b=0$, 8 or 32. At zero, calibration relies entirely on historical targets. At positive $b$ each adapted base law puts weight $b/(b+16)$ on the new empirical law. Direct estimation uses the $b$ fresh targets alone. A base-rule audit only covers the law before this adaptation. The affine control requires historical pairs. The control variate additionally requires fresh pairs. The comparison uses a historical plug-in coefficient and a finite-grid CDF projection. \citet{han2024} describe an adaptive multifidelity estimator beyond the paired control evaluated here.

\paragraph{Accuracy and uncertainty.} The tail and KS comparisons use the same 11,760 forecasts from 20 physical replicates. Each campaign used 163,840 cheap-side states, 8,960 operational target-side states and 81,920 separate evaluation chains. For each of 40 outer empirical CDFs, 2,048 independent reference draws give a simultaneous truth-only KS radius of .04244 across the 40, conditional on predictions. Seed variation and shifts in the operating conditions contribute additional uncertainty. Even allocating .025 to a single bounded target event at $n_Y=64$ gives half-width $\sqrt{\log(80)/128}\simeq .185$. No physical rule earned an adequacy or cheapest-adequate certificate.

The tolerances were .05 for normalized mean, second raw moment and tail probability, and .10 for full-law KS. Variance was descriptive. In a binary synthetic comparison all four objectives led to the same choice and tied in all 40 replicates. On three support levels a cheaper constant can match a symmetric target mean while missing its second moment, tail and CDF. Mean selection chose the cheaper option in 26/40 replicates. Its mean error change relative to KS selection was $-.002393$ (pointwise 95\% interval [$-.004849,+.000064$]), with 15 improvements, 17 ties and eight losses. The other selectors tied. These fixture costs are symbolic.

\subsubsection{Where a cost advantage would have to come from}

In the comparison-blind pilot, constructing one 2,048-mass state took a median $18.93\,\mu$s and solving for its largest eigenvalue took $493.55\,\mu$s. Individual descriptor medians ranged from $0.97$ to $10.95\,\mu$s. Seven repeats each timed a batch of eight states per operation. The pilot metadata-import amendment lacks contemporaneous independent sign-off.

At $H=1,10,100$ deployments the cost is $C_{\rm train}+H C_{\rm deploy}$. The component sums include acquisition, reference solves, evaluation of all proposed descriptors, fitting, audit, mapping and any adaptation. At the largest budgets with 32 new targets and ten deployments in the middle regime, guided selection cost .9038 wall seconds versus .1569 for direct estimation, at mean KS .1446 and .1481. Both missed the .10 requirement. Seven within-seed timing sums quantify machine variation. Of 218,680 component CPU readings, 201,388 were zero at clock resolution. Timing repeats and nested budgets reuse the same physical replicates.

The paired control illustrates how reference access changes the mathematics. Let $V$ be a fixed proxy, let $b$ fresh pairs give averages $\bar Y_b,\bar V_b$, and let $n$ independent cheap states give $\bar V_n$. For the raw mean estimator $\bar Y_b+\beta(\bar V_n-\bar V_b)$, conditional on fixed $\beta$ and common sampling laws,
\[
 \Var(\widehat \mu)=\frac{\Var(Y)}{b}-\frac{2\beta\operatorname{Cov}(Y,V)}{b}
       +\beta^2\Var(V)\left(\frac1b+\frac1n\right).
\]
Thus the optimal coefficient includes $n/(n+b)$ times the population regression slope when $\Var(V)>0$. The implemented comparison uses a historical plug-in slope; changing deployment laws can change its efficiency. For a CDF the paired corrections apply to indicators on a grid and a projection restores a valid CDF. Unbiasedness of a raw mean correction does not imply unbiasedness of this projected CDF.
\paragraph{Reproduction.}
In the companion, \path{replay/recorded/splits.json} gives recorded row memberships; \path{replay/proposals/STREAMS.jsonl}, \path{replay/binary/STREAMS.tsv} and \path{replay/chains/STREAMS.json} identify random streams by scientific role. Repeat runs with identical seeds test implementation consistency. The proposal intervals use differences within shared replicates. The physical intervals use one difference per seed after averaging the two outer conditions. Time measurements and overlapping budgets add no independent replicates.

\subsection{Design of the static comparisons}\label{app:static-methods-details}
\paragraph{Individual records and whole environments.}
Appendix~\ref{app:access} gives the split membership rules for the archived given-source summaries and the separate 14 whole-environment holds. In the archived comparisons, the inclusive tail cutoffs were 30 MPG, wine quality score 7 and 6,000 rentals/day. Each stochastic split score averaged the individual-record RMSE over 20 draws. The annual Bike comparison and four rolling tests in those summaries differ from the five quarterly holds and annual hold used for descriptor selection. The latter annual and quarterly tests share days. These previously examined panels provide descriptive comparisons.

For the four model-year blocks, four sulphates strata and six Bike holds, the primary descriptor comparison used the same pooled quantile fitting rule. We compared full selection separately with sign choice and with the locked historical forecast. Each contrast asked whether the comparator's mean outer KS minus full selection's mean outer KS strictly exceeded .01 within the panel. The fixed descriptor and sign required no validation choice. The historical rule could refit on all development targets. Ordinary least squares and conditional nearest neighbors had access to historical pairs. Appendix~\ref{app:access} lists the menus and historical forecasts. Table~\ref{tab:families} distinguishes projecting the joint fit to observed Wine scores before selection from changing the fitting objective. Pooled quantiles and the finite-grid worst-KS fit preserve the training score support and integrate ties.

\paragraph{Proposal and audit readouts.}
For the equal-count comparison in Appendix~\ref{app:static}, each policy drew eight functions without replacement. Guided sampling assigned fourfold weight to functions involving a nominated coordinate. Correct, partial and misleading nominations shared the uniform comparison within each replicate. We recorded whether a menu included a generating equivalent, then whether selection recovered one conditional on inclusion. Selection regret was the locked choice's mean KS across the two outer environments minus the lowest such mean among signed members of its own menu. This hindsight comparison used outer targets for scoring only. Empirical adequacy required worst outer KS at most .10. The practical gain criterion compared uniform minus guided mean KS with .01 using pointwise paired 95\% $t$ intervals. Appendix~\ref{app:static}, subsections B.2 and B.3, gives the common target budgets, separate operations and CPU-tariff comparisons, and binary audit design.

The 1,300 binary trials provided 100 trials per condition. After locking, we assessed simultaneous 95\% bounds for adequacy at .20, improvement over historical targets by more than .01, and strict separation from every rival. Exact population losses let us count false assertions as well as abstentions. We used one-sided exact 95\% binomial upper bounds per condition. In the dependence check the audit treated observations from 64 independent blocks as 8,192 independent rows. The earlier 440 archived abstentions have their own denominator.

\paragraph{What a reference purchase buys.}
For a 2,048-mass chain the inclusive threshold was 23.60146 rad/s, three quarters of the physical upper bound. Mean and second raw moment used the frequency scaled by that bound. Scalar errors had tolerance .05, and the full distribution had KS tolerance .10. The cost and observable comparisons shared 11,760 forecasts from 20 independent physical replicates. Appendix~\ref{app:static}, subsection B.4, specifies the combinations of cheap states and historical references, the charges at one, ten and 100 deployments, and the historical pairs required by the affine control. With zero, eight or 32 fresh references per held-out environment, only the positive budgets permitted direct estimation or a control variate using fresh pairs. The 2,048 reference chains per outer environment reserved for evaluation were additional to those purchases. The paired intervals use one difference per replicate after averaging the two outer environments. Repeated timings on the same chains measure variation in cost.

\subsection{Static comparisons and additional controls}\label{app:static-results-details}

\subsubsection{Paired holdouts and descriptor choice}\label{sec:attrib}
Table~\ref{tab:original} gives the archived given-source results, including draw and point RMSE, whole-distribution errors and inclusive threshold errors. OAL used paired training covariance to set the orientation. The calendar model used additional temporal inputs on both the annual and the rolling Bike splits.

\begin{table*}[!t]
\centering
\caption{Method I corrected holdouts. Means over 50 splits for Auto and Wine, one annual or four rolling Bike splits. Each stochastic score averages 20 draws per split. RMSE and \(W_2\) use MPG, score units, or rentals/day. Tail MAE uses thresholds 30 MPG, score 7, and 6,000 rentals/day.}
\label{tab:original}
\small
\begin{tabular}{@{}lllrrrr@{}}
\toprule
Dataset & Rule & Output & Paired RMSE & \(W_2\) & KS & Tail MAE \\
\midrule
Auto MPG & Pairwise (OLS) & Point & 4.341 & 2.717 & 0.171 & 0.059 \\
 & OAL & Draw & 4.615 & 1.443 & 0.096 & 0.046 \\
 & Scalar isotonic & Point & 4.272 & 2.013 & 0.141 & 0.039 \\
 & Target resampling & Draw & 10.945 & 1.793 & 0.130 & 0.054 \\
 & Multifeature KNN draw & Draw & 5.356 & 1.370 & 0.100 & 0.042 \\
\addlinespace
Red Wine & Pairwise (OLS) & Point & 0.704 & 0.474 & 0.468 & 0.127 \\
 & OAL & Draw & 0.851 & 0.273 & 0.039 & 0.023 \\
 & Rounded OLS & Point & 0.769 & 0.440 & 0.102 & 0.101 \\
 & Scalar KNN draw & Draw & 0.992 & 0.272 & 0.040 & 0.022 \\
 & Target resampling & Draw & 1.137 & 0.283 & 0.043 & 0.024 \\
\addlinespace
Bike annual & Pairwise (OLS) & Point & 2458.4 & 2265.2 & 0.642 & 0.489 \\
 & OAL & Draw & 2383.2 & 2142.9 & 0.598 & 0.486 \\
 & OLS block residual & Draw & 2583.9 & 2147.8 & 0.550 & 0.465 \\
 & Calendar AR, richer inputs & Draw & 1481.3 & 965.6 & 0.322 & 0.293 \\
\addlinespace
Bike rolling & Pairwise (OLS) & Point & 1905.6 & 1735.6 & 0.692 & 0.472 \\
 & OAL & Draw & 1880.6 & 1462.6 & 0.524 & 0.306 \\
 & Calendar AR, richer inputs & Draw & 1270.1 & 594.1 & 0.177 & 0.075 \\
\bottomrule
\end{tabular}
\end{table*}

For the separate whole-environment holds in Table~\ref{tab:attrib}, full pooled selection on Wine gained .01854 in mean KS over sign selection (two wins and two ties across sulphates strata) and .13309 over target history (four wins). Its point RMSE was higher than that of target history, .89756 versus .86265 score units. On Auto the historical increasing orientation for weight gave mean KS .51101. Fixing the decreasing orientation gave .29848 and expanding the menu gave .29987. On rolling Bike the expanded menu gained .08813 over sign selection but lost .13971 to target history.

On the overlapping annual Bike hold, the pooled full menu gave probability .00357 to a day with at least 6,000 rentals. The observed fraction was .48907, an absolute error of .48550. The comparison also depends on which target values a fit can produce. For the separate joint Wasserstein fit on Wine, projection to observed score levels before selection improved full-menu KS, but sign selection alone in the projected family did better. Table~\ref{tab:families} gives the native, projected and support-matched controls on the same rows.

\subsubsection{Proposal coverage and held-out error}\label{sec:proposals}
In 40 paired replicates of the product comparison, the correctly guided and uniform proposals had mean outer KS .14492 and .18442, respectively. The paired gain was .03950 (pointwise 95\% interval [.01831,.06069]). With a misleading hint the mean gain was $-.00455$. In the duplicate regime, guidance increased the inclusion of an equivalent expression from 9/40 to 15/40 but gained only .00009 on average. The fixed increasing coordinate beat both uniform and correctly guided proposals in the duplicate, scalar-mixture and tilt regimes (Table~\ref{tab:proposals}).

\begin{figure}[htbp]
\centering\includegraphics[width=.75\linewidth]{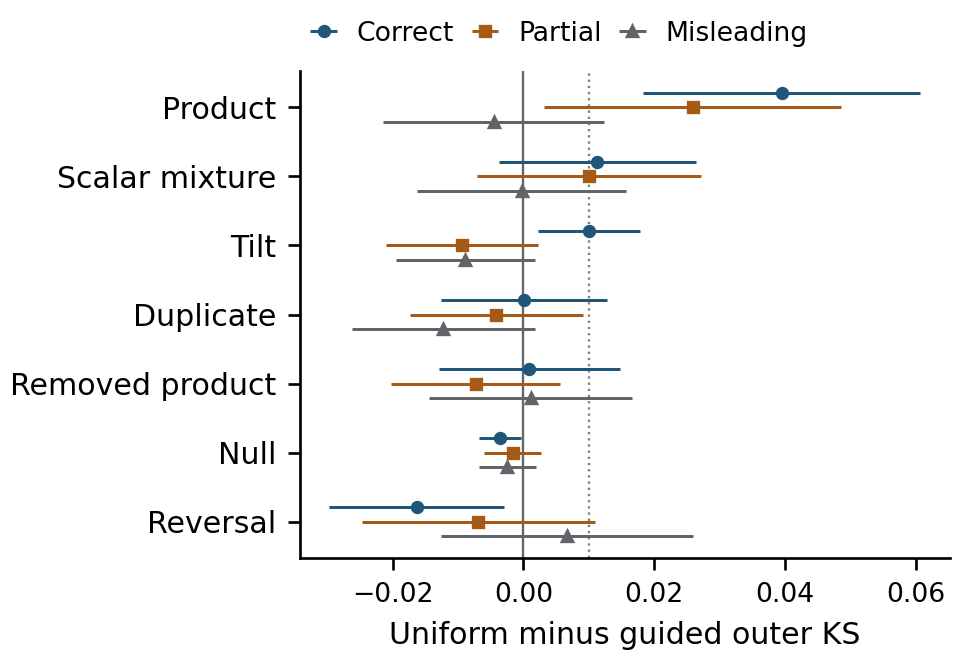}
\caption{Outer KS gain from guided proposals relative to uniform proposals under equal candidate counts. Dots, squares and triangles denote correct, partial and misleading hints. Lines give pointwise paired 95\% intervals across 40 replicates. The dotted line marks the .01 practical margin.}\label{fig:proposals}
\end{figure}

Figure~\ref{fig:proposals} shows all three hint types across the seven regimes. Five of 21 equal-count mean gains exceeded .01 and twelve were negative. In the null regime even the full bank missed worst outer KS .10. Under reversal the guided selector recovered the development coordinate on all five inclusions, yet its outer KS of .39901 exceeded the errors for uniform proposals (.38270) and target history (.22662). The 280 trials also underlie the operations and CPU comparisons in Appendix~\ref{app:static-methods-details}.

\subsubsection{Selection, certification and transfer}\label{sec:cert}
Across 5,040 proposal records sharing samples and menus, the audit found no member it could certify at KS tolerance .10. In the separate binary experiment, Table~\ref{tab:cert} gives the decisions for both map families on the same 1,300 trials. In every trial of the primary comparison, both families selected the population winner. At 256 observations per stream neither family jointly certified adequacy, usefulness and separation in any of the 100 trials. At 4,096 both did so in 100/100. The 440 earlier abstentions on anchor and pooled fits belong to a separate series.

Two failures had different causes. Treating 64 independent blocks as 8,192 independent observations produced at least one false assertion across the two menus in 39/100 trials. Under outer reversal the audit was valid and both families earned joint certificates in all 100 trials. After reversal, mean population KS was .20000 for fixed and .20489 for fitted maps, versus .10000 for target history. Appendix~\ref{app:static-methods-details} specifies the tolerances and sampling assumptions. Table~\ref{tab:cert} also gives the copy, null and absent cases.

\subsubsection{Chain observables and the cost of reference measurements}\label{sec:cost}
For a simulated chain of 2,048 masses with fixed ends, let $M$ and $K$ denote its mass and stiffness matrices. Its highest undamped angular frequency in rad/s is
\[
Y=\sqrt{\lambda_{\max}(M^{-1/2}KM^{-1/2})}.
\] The threshold includes equality at three quarters of the physical frequency bound (23.60146 rad/s to the precision shown). The cost and observable analyses share 20 independent replicates. Each replicate's error averages the middle and clustered outer conditions.

\begin{figure}[htbp]
\centering\includegraphics[width=.86\textwidth]{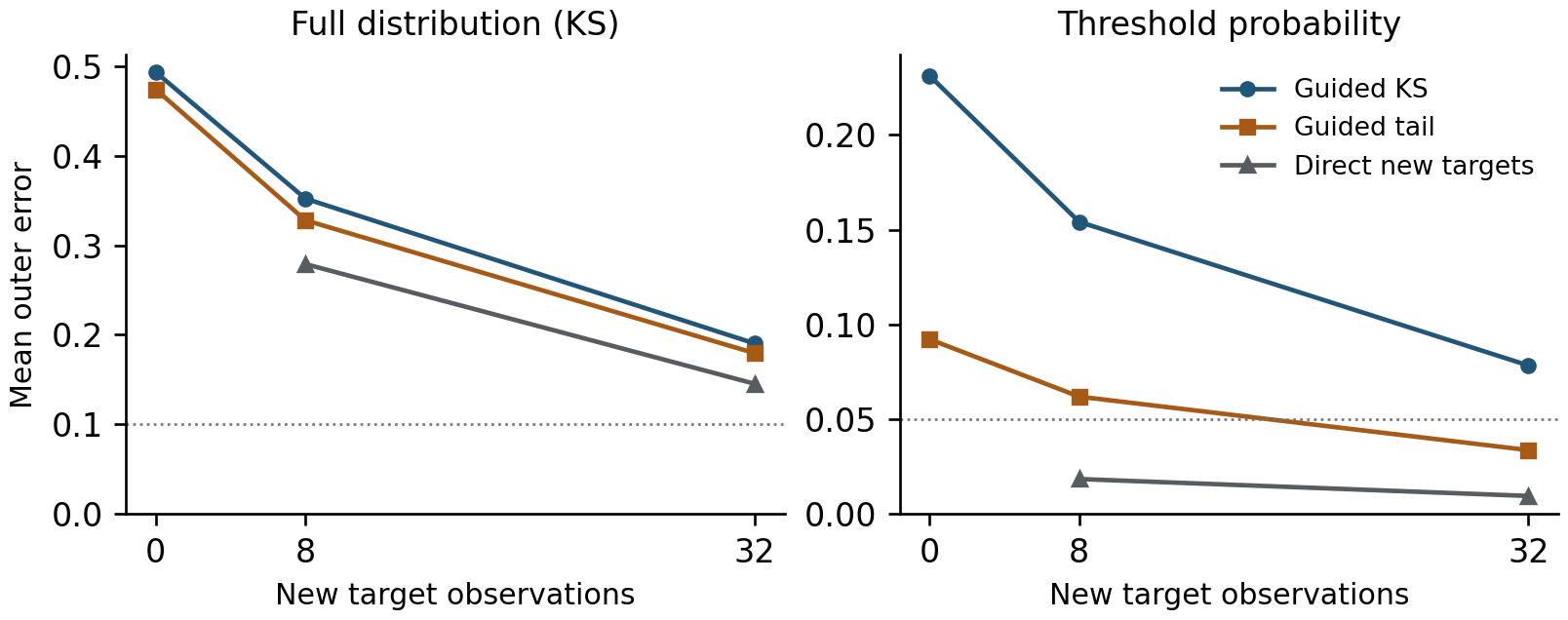}
\caption{Generalized OAL with experience-guided proposals, selected for KS or for tail error, compared with direct estimation when new targets are available. Each point averages the two outer environments within each of 20 physical replicates at the largest historical budgets. Dotted lines show the prespecified accuracy requirements. Lines connect measured budgets only.}\label{fig:physical}
\end{figure}

At 1,024 cheap states and 64 historical targets per development group, with zero new targets, switching guided selection from KS to tail error changed the descriptor in 16/20 replicates. The paired change in tail error was $-.13909$ (pointwise 95\% interval [$-.2403,-.0378$]), with 12 improvements, four ties and four reversals. At the same budget, the paired intervals for selecting on the mean or the second raw moment instead of KS included zero. Figure~\ref{fig:physical} shows how new reference measurements affect the estimates. With 32 fresh targets, tail error was .07841 for KS selection, .03374 for tail selection and .00956 for direct counting. Table~\ref{tab:observable} gives all four errors for each selector at the largest historical budgets.

\begin{table}[htbp]\centering
\caption{Guided selectors and comparators at the largest historical budgets. Each cell is a mean macro outer error over 20 seeds. Scale the normalized mean and second-moment errors by the physical frequency bound and its square to obtain native units.}\label{tab:observable}
\begin{tabular}{r l rrrr}\toprule New references & Selection / comparator & Mean & Second moment & Tail & KS\\\midrule
\loadrows{tables/observables}\bottomrule\end{tabular}
\end{table}

On full-law KS a fixed proxy based on neighboring masses and springs, with its sign selected, beat the guided menu in all 18 budget cells. At the largest historical budget with 32 new targets, guided minus direct KS was .0450 (pointwise 95\% interval [.0182,.0718]). Guided selection exceeded .10 in each outer condition at every budget. Table~\ref{tab:cost} also shows the affine estimator with historical pairs and the control variate with additional fresh pairs. Appendix~\ref{app:static} gives the seven within-seed timing repeats, clock-resolution limit and pilot qualification, together with the binary ties and inconclusive three-level mean comparison.

\begin{table}[htbp]
\centering\small
\caption{Chain macro outer KS at 1,024 cheap states and 64 historical references per development group. Columns give new reference counts. The affine rule uses historical pairs; the control variate also needs new pairs.}\label{tab:cost}
\begin{tabular}{lrrr}\toprule
Rule&0&8&32\\\midrule
\loadrows{tables/cost}
\bottomrule
\end{tabular}
\end{table}

\section{Path sampling, transforms and secondary diagnostics}\label{app:path}
\subsection{Generator, access and decision order}
Each source descriptor reads a pair of stationary signs as $X_j=2s_1+s_2$. The target uses a separate bath with output $s_1+s_2/2$ rad/ps. A dimensionless operating coordinate $u$ controls the target relaxation rates $q(u)=(0.5+u,2+1.6u)$ in ps$^{-1}$. In the matched library the three source rate pairs are $(3.4,5)$, $q(u)$ and $(0.18,0.5)$. The equivalent library replaces the third pair by an exact copy of the second pair, sample for sample. In the absent library we replace the second pair, $q(u)$, by $(4.5,7)$ and keep the matched library's first and third pairs. In the shift condition the target alone adopts the fast pair at $u=1.25$. Marginal screening cannot distinguish these rates at the population level.

At $u=.375$ each replicate included eight design-only source paths and eight design-only target paths; the menu was specified without inspecting them. At each fit coordinate ($0,1$) and selection coordinate ($.25,.75$) the experiment used 32 source and 32 target paths of length 128. Map fitting used both fit ensembles and known equal atom masses. All three increasing maps were fixed during selection. Each selector took the first descriptor within $10^{-12}$ of its minimum worst-environment score. The historical rule chose equal pooling or linear interpolation of trajectory laws, clamped to the nearest endpoint outside the fit range. It minimized worst validation covariance loss with pooling first on ties. It then rebuilt its forecast from both fit and selection target ensembles. The comparison did not include parametric extrapolation of relaxation rates. The audit at $.25,.75$ used 32 fresh paths per side per coordinate. At each outer coordinate ($.5,1.25$), 32 ordered source paths were supplied, zero new target paths were available to the estimator, and 96 target paths served only for evaluation. Predictions were sealed before audit and outer references were opened.

A cancellation defect stopped the first implementation before any trial ran. A prospectively approved operational repair retained the scientific design. The complete experiment used 24 independent replicates in each of four scenarios. Each source, target and shuffle stream was keyed separately. The companion supplies 2,112 PCG64 seed keys in \texttt{dynamics/STREAMS.tsv} and regenerates all 1,728 raw arrays. For each paired mean contrast in Table~\ref{tab:process} we first averaged the two outer coordinates within replicate and subtracted the two methods' losses in the stated order. The two-sided pointwise 95\% interval uses the mean of the 24 differences, their sample standard deviation divided by $\sqrt{24}$ and a $t_{23}$ critical value. Coordinates, windows, serial samples and repeated executions are not independent replicates.
\subsection{Covariance and spectral estimators}
For $n$ paths write $z_{ibj}$ for sample $j$ of window $b$, with $b=1,\ldots,8$ and $j=0,\ldots,15$. The stationary ensemble mean is known to be zero. For $k=0,\ldots,15$ use
\[
 \widehat C_k=\frac{\sum_{i=1}^{n}\sum_{b=1}^{8}\sum_{j=0}^{15-k}z_{ibj}z_{ib,j+k}}{8n(16-k)} .
\]
The eight disjoint windows partition a trajectory's 128 observations. No pair crosses a window boundary. Centering each trajectory by its own sample mean would change these results. The site-specific centering in the ice calculation answers a different physical question.

For $M=16$ sampled values the finite-window Fourier diagnostic was the Bartlett sum
\[
 S_M(\omega)=d\!\left[C_0+2\sum_{k=1}^{M-1}(1-k/M)C_k\cos(\omega kd)\right].
\]
Expanding the squared modulus of the rectangular-window Fourier transform and counting $M-k$ pairs at lag $k$ gives this expression for the expected periodogram. Similarly $\Var(d\sum_{j=0}^{M-1}\delta A_j)=Md S_M(0)$. The phase sum has duration $Md=1.6$ ps; the last covariance lag in the integral is $(M-1)d=1.5$ ps. For $C=\sum_i b_i e^{-\lambda_i|\tau|}$ with positive rates the missing one-sided area after $L$ is $\sum_i b_i e^{-\lambda_i L}/\lambda_i$. A small finite-window error can coexist with a large missing contribution from slow relaxation.

There are 33 angular frequencies $\omega_j=j\pi/(32d)$ from zero through Nyquist. With $B=\pi/d$ and $a_j=|\widehat S_M(\omega_j)-\widehat S_{M,Y}(\omega_j)|$, the reported band-averaged error is
\[
 \frac{1}{B}\int_0^B |\Delta S_M(\omega)|\,d\omega
 \ \simeq\ \frac{a_0/2+\sum_{j=1}^{31}a_j+a_{32}/2}{32}.
\]
For the truncated covariance integral the error is $|L\sum_{k=0}^{15} w_k\Delta C_k|$, with $L=1.5$ ps and the weights of Eq.~\eqref{eq:grid}. Cancellation across lags is possible here. For each window let $B=d\sum_{j=0}^{15}z_j$. Its direct real response is $H=\E\cos B$, estimated by averaging window cosines. The Gaussian second-cumulant factor is $G=\exp[-\Var(B)/2]$. For a historical mixture, average the component responses to obtain $H$ and the component zero-mean second moments before calculating $G$.

On the same 24 matched replicates, covariance versus marginal selection gave finite-window spectral errors .00651 versus .04256 and truncated integral errors .05695 versus .38474, both in (rad/ps)$^2$ ps. Phase variance errors were .08296 versus .64962 rad$^2$. For the dimensionless responses, let $f$ denote a forecast law and $Y$ the held-out target law. Applying the same Gaussian approximation to the covariance-selected and historical target-only forecasts gave mean errors $|G_f-H_Y|$ of .07809 and .07057, respectively. Direct evaluation against the same target gave $|H_f-H_Y|$ of .02737 and .04268 in the same order. History won on the approximation and covariance selection won on the direct comparison. Marginal screening had direct-response error .21307. Comparing two Gaussian factors instead gave $|G_f-G_Y|=.01853$ on average for covariance selection. The switching model measures phase on supplied paths. An ice line shape additionally requires the optical factors in Section~\ref{sec:ice}.

\subsection{Limits of second-order information}
Even complete second-order agreement can miss a physically relevant joint dependence. Form independent blocks $(U,V,UV)$ of two independent fair signs and their product; choose the origin uniformly among the three block phases. This gives a stationary sequence. Distinct entries within a block are pairwise independent, and entries in different blocks are independent conditional on the phase. All one-time laws and all covariances therefore agree with those of IID fair signs. A consecutive triple coincides with a full block one-third of the time, giving product one. Across a boundary its mean product is zero. Its unconditional mean product is therefore $1/3$, compared with zero for IID signs. Equality of spectra here leaves distinct path laws.
\paragraph{Forecast-origin information.}

With a contemporaneous source ensemble one can calculate $O(P_{X,t}K)$ for a given operating condition. With observed source paths one can estimate the surrogate's covariance in a held-out environment. Future prediction has a different information set. At origin $t$ suppose one has a forecast $\widetilde A_{t+h\mid\mathcal I_t}$ of the conditional source law, with true source and target conditional laws $A_{t+h\mid\mathcal I_t},B_{t+h\mid\mathcal I_t}$. For a locked monotone map the forecast KS error is bounded, conditionally, by
\[
 \dk(\widetilde A K,B)\le \dk(\widetilde A,A)+\dk(AK,B).
\]
The two terms concern source forecasting and conditional mapping stability. Future paths, rather than just one future marginal, are needed for a future covariance. The switching experiment supplied the ordered source paths at each held-out condition. It did not test prediction from a forecast origin.

\subsection{Design of the ordered-path comparison}\label{app:path-methods-details}
The four scenarios tested matching relaxation rates, an exact path copy, an absent match and a change to the target rates alone at the shifted coordinate. Each contributed 24 independent replicates from the approved repair. Appendix~\ref{app:path}, subsection C.1, specifies the rate pairs, the eight design-only paths on each side and the fit, selection and fresh audit draws of 32 paths per side per coordinate. The menu was specified without inspecting the design paths. The selectors used the same three fitted increasing maps. The historical comparator could rebuild its trajectory law from fitting and selection targets after choosing pooling or interpolation. At each of the two outer coordinates the estimator could use 32 contemporaneous source paths. The 96 target paths per coordinate were reserved for scoring. Forecasts were sealed before opening either the audit or the outer targets.

A continuous integral of absolute covariance differences over lags defines a possible selection criterion (Eq.~\eqref{eq:corr}). The executed comparison used Eq.~\eqref{eq:grid} on the worst validation environment for each candidate. It weights absolute variance error by .20 and trapezoid-averaged absolute covariance error by .80, then divides by target variance. The grid has 16 lags spaced 0.1 ps apart and includes zero in both terms. With the stationary mean known to be zero, each covariance estimate uses pairs within eight disjoint windows of 16 samples on each path. Controls used marginal KS, the fixed first descriptor, pooled or interpolated historical target path laws, and a within-path shuffle.

For the primary matched comparison we first averaged each method's losses over the two outer coordinates within replicate. The lower endpoint of the pointwise paired 95\% $t$ interval for marginal minus covariance loss had to exceed .02. Absolute adequacy required loss at most .10 at both coordinates. The replicate supplies one paired difference, however many lags or windows enter its score. Appendix~\ref{app:path}, subsection C.2, gives the finite-window spectrum, truncated covariance integral and phase diagnostics associated with Eqs.~\eqref{eq:psd} and~\eqref{eq:phase}. Both the direct mean cosine of the forecast phase and its Gaussian second-cumulant approximation were scored against the direct target mean cosine.

\subsection{Relaxation curves, phase response and switching controls}\label{app:path-results-details}
For a real stationary signal $A(t)$ with finite second moment, write $\delta A(t)=A(t)-\E A(t)$. The connected autocovariance $C_A(\tau)=\E[\delta A(0)\delta A(\tau)]$ measures the tendency for fluctuations a lag $\tau$ apart to have the same or opposite signs, weighted by their amplitudes. Normalizing by $C_A(0)>0$ gives relative decay and discards the variance. For a nonstationary signal, use the two-time covariance $C_A(t,s)=\E[\delta A(t)\delta A(s)]$, centering at each time's own ensemble mean.

When $C_A$ is integrable, the power spectral density in angular frequency is
\begin{equation}
 S_A(\omega)=\int_{-\infty}^{\infty}e^{-i\omega\tau} C_A(\tau)\,d\tau .
 \label{eq:psd}
\end{equation}
Here $\omega$ resolves oscillations along a trajectory. The eigenfrequency in Section~\ref{sec:static} characterizes a single chain configuration. $S_A$ has units of $A^2$ times time, and its uniform error is bounded by $\int_{\mathbb R}|\Delta C(\tau)|\,d\tau$ for an integrable covariance error. A finite lag grid leaves interpolation, sampling and the unobserved tail to account for. Without integrable covariance, the spectrum may need to be expressed as a measure.

In an equilibrium Green--Kubo relation, a one-sided integral can measure a transport coefficient when the signal and prefactors follow from the physics \citep{kuboI,kuboII}. For a tagged particle in a classical, isotropic, three-dimensional equilibrium system at rest, integrating velocity gives displacement. Dividing its mean-square value by $6t$ in the diffusive limit gives $D=\tfrac13\int_0^\infty\E[\mathbf v(0)\cdot\mathbf v(t)]\,dt$, assuming stationary velocities with finite second moments and a convergent integral. Thermal conductivity requires the equilibrium heat current and its temperature and volume factors.

For a deterministic map, applying the same fitted function to each observation preserves the source ordering. A stochastic map must specify how the random draws at different times are coupled.

For a finite accumulation $B_T=\int_0^T\delta A(t)\,dt$, each lag contributes in proportion to the time pairs available at that lag. Integrating the stationary covariance gives
\begin{equation}
 \Var(B_T)=\int_0^T\!\int_0^T C_A(t-s)\,ds\,dt
           =2\int_0^T(T-\tau)C_A(\tau)\,d\tau .
 \label{eq:phase}
\end{equation}
For angular-frequency fluctuations, $B_T$ is a phase in radians. If the accumulated phase is centered Gaussian, $\E e^{-iB_T}=\exp[-\Var(B_T)/2]$ exactly. Jointly Gaussian fluctuations suffice. Gaussian one-time marginals alone leave the phase law undetermined. The error in the second-cumulant exponent is bounded by $\int_0^T(T-\tau)|\Delta C(\tau)|\,d\tau$, while higher cumulants can alter the response even at identical covariance (Appendix~\ref{app:path}).

\subsubsection{Comparison of switching rates}\label{sec:process-test}
In the switching model, two independent stationary signs contribute amplitudes 1 and $1/2$ rad/ps. Flipping sign $i$ at rate $\lambda_i/2$ gives covariance $e^{-\lambda_1|\tau|}+\tfrac14 e^{-\lambda_2|\tau|}$ in (rad/ps)$^2$. Changing either rate changes the decay while leaving all four values equiprobable. For candidate $c$ with a fixed path map, Generalized OAL could minimize the worst integrated covariance discrepancy over validation environments $e\in D$, with lag weight $w\geq0$,
\begin{equation}
 S_C(c)=\max_{e\in D}\int_0^L w(\tau)
       |C_{\widehat A_c,e}(\tau)-C_{Y,e}(\tau)|\,d\tau .
 \label{eq:corr}
\end{equation}
This criterion compares one observable of each path law. Adapted process distances compare laws together with their temporal information structure \citep{backhoff}. The experiment in Section~\ref{sec:methodology} used a finite grid and a separate variance penalty. For the covariance difference $\Delta_{ce,k}$ at lag $kd$, $d=0.1$ ps, its loss was
\begin{equation}
 D_e(c)=\frac{0.20\,|\Delta_{ce,0}|+
          0.80\sum_{k=0}^{15} w_k|\Delta_{ce,k}|}{1.25\,(\mathrm{rad/ps})^2},
 \qquad w_0=w_{15}=1/30,\quad w_1=\cdots=w_{14}=1/15 .
 \label{eq:grid}
\end{equation}
The target variance sets the scale. Zero lag enters both the variance penalty and the trapezoid through 1.5 ps.

Appendix~\ref{app:path-methods-details} gives the path counts, locks, validation rule and paired scoring unit. The finite-window spectrum, truncated integral and accumulated phase use the estimators in Appendix~\ref{app:path}, subsection C.2. The last covariance lag is 1.5 ps, whereas the phase accumulates over 1.6 ps. C.3 gives a stationary counterexample with identical one-time laws and covariances but different three-time dependence. An observable such as the first time a trajectory reaches a threshold needs information about sequences of visits.

\begin{table}[htbp]\centering
\caption{Dimensionless outer covariance loss. The first two columns use Generalized OAL with covariance or marginal selection; fixed uses given-source OAL. The historical rule uses target history and the operating coordinate. Gains are marginal minus covariance loss, with pointwise paired 95\% intervals across 24 replicates. Each replicate averages the same two coordinates.}\label{tab:process}
\begin{tabular}{@{}lrrrrl@{}}\toprule
Scenario & Covariance & Marginal & Fixed & Historical & Gain [interval] \\\midrule
Matched & 0.03620 & 0.17118 & 0.17002 & 0.04356 & 0.13498 [0.09061, 0.17935] \\
Equivalent & 0.03264 & 0.12003 & 0.17500 & 0.04049 & 0.08740 [0.05711, 0.11768] \\
Absent & 0.17413 & 0.21836 & 0.16766 & 0.04322 & 0.04423 [0.01593, 0.07253] \\
Shift & 0.06899 & 0.15534 & 0.12116 & 0.09306 & 0.08635 [0.03069, 0.14200] \\
\bottomrule\end{tabular}\end{table}

In the matched library, covariance screening chose the middle descriptor in 24/24 replicates and marginal screening in 5/24. Their paired difference in mean loss, marginal minus covariance, was .13498 (pointwise 95\% interval [.09061,.17935], Monte Carlo standard error .02145). The lower endpoint cleared the registered .02 margin. The weighted lag contribution fell from .16637 to .03127, while the explicit variance penalty rose from .00482 to .00493. Historical target-only loss minus covariance-selected loss was .00736 [$-.00374,.01845$], with history winning nine replicates. Shuffling preserved matched KS (.02947) and absolute variance error ($0.03081\,(\mathrm{rad/ps})^2$) while increasing covariance loss from .03620 to .22724. C.2 reports the paired-arm mean errors for the spectrum, truncated integral, phase variance and direct and Gaussian response calculations.

In the equivalent library the third descriptor copied the middle paths sample for sample, and menu order broke their tie. In the absent library only the middle rate pair was replaced, by $(4.5,7)$ ps$^{-1}$, leaving the first and third pairs fixed as in C.1. History beat covariance selection in all 24 replicates and met the .10 worst-outer tolerance in 21. Covariance selection met that tolerance in 24/24 matched, 24/24 equivalent, 0/24 absent and 8/24 shifted replicates.

In the shift scenario only the target adopted the first pair's rates, and only at $u=1.25$. There the fixed descriptor gave loss .02263 versus .10786 for covariance selection and won all 24 paired comparisons. Marginal screening gave .10359 and tied the fixed descriptor in the 15 replicates in which it chose it. History gave .15803. The covariance-selected rule had passed 23/24 audits at familiar coordinates. Table~\ref{tab:process} averages $u=.5$ and $u=1.25$ within replicate. Figure~\ref{fig:process} shows only the latter. These comparisons use contemporaneous observations. Forecast-origin skill and acquisition savings remain untested.

\subsection{Frequency mapping and optical response in ice}\label{app:ice-details}\label{sec:ice}
For the OH and OD stretches of dilute HOD, \citet{li2010ice} calibrated the projected field $E$ against electronic-structure wavenumbers $\nu$ in cm$^{-1}$ from about 1,700 clusters drawn from liquid water at 300 K. Equation, page and figure locators below refer to the October 2009 author manuscript underlying the 2010 publication.

Li and Skinner matched the lower tail of the field density $P$ to the upper tail of the wavenumber density $p$ (October 2009 author manuscript, \S II.B, pp.~9--10, Eq.~5),
\[
 \int_{\nu(E)}^\infty p(\nu')\,d\nu'
   = \int_{-\infty}^{E} P(E')\,dE'.
\]
The review by \citet[\S 4.13, Eq.~112]{baiz2020} gives the same opposite-tail rule. A larger field includes more probability in the lower tail, so the matching wavenumber threshold decreases.

Li and Skinner approximated the numerical map by a quadratic. According to the author-side inspection of Fig.~1, each fit was compared with the electronic-structure frequency for the same cluster. The distribution-derived quadratic gave paired root-mean-square errors of 47 (OD) and 68 (OH) cm$^{-1}$. The least-squares fits gave 41 and 59 cm$^{-1}$, respectively. The quadratic approximation can introduce error in the matched distribution, and using the liquid calibration in ice assumes transfer across phases.

Mapping an ordered field trajectory gives the instantaneous angular frequency $\omega(t)=2\pi c\nu(E(t))$, with $c$ the speed of light in consistent units. The optical measurement also weights the accumulated phase. In the authors' mixed quantum/classical, isolated-chromophore approximation, an IR component at observation frequency $\Omega$ is
\[
 I(\Omega)\ \propto\ \operatorname{Re}\int_0^\infty
 e^{i\Omega t-t/(2T_1)}
 \E\!\left[m_p(t)m_p(0)\exp\!\left(-i\int_0^t\omega(s)\,ds\right)\right]dt .
\]
The transition-dipole component $m_p$ weights the response through its values at both endpoints and the lifetime $T_1$ damps the response. Raman scattering uses endpoint polarizabilities (author-manuscript Eqs.~3--4, p.~7).

For 432 waters in one quenched proton-disorder configuration at 245 K, the authors centered each chromophore's frequency at its own time mean to separate thermal fluctuations from static site differences (Eq.~8, p.~17). In the 300 K liquid they found a recurrence near 145 fs and slower relaxation over roughly a picosecond. Ice showed faster initial decay and several recurrences (Fig.~12). Fourier analysis distinguished a bending feature near 60 cm$^{-1}$ in oxygen velocity from stronger coupling of frequency fluctuations to an intermolecular stretch near 230 cm$^{-1}$ (Fig.~14). These fluctuation spectra resolve modulation of the stretch frequency. Computing the optical line itself requires the phase and transition weights above.

For the thermal frequency fluctuations, $\Delta^2=C(0)$ gives the variance and $\tau=\int_0^\infty C(t)/C(0)\,dt$ the correlation time. With fixed orientation, the Condon approximation and independent Gaussian static disorder, the second-cumulant treatment in the fast thermal relaxation limit gives a Gaussian static factor times an approximately exponential homogeneous factor. Its decay rate in angular units is $T_2^{-1}=\Delta^2\tau+(2T_1)^{-1}$ (Eqs.~9--12, pp.~18--19). The symmetric approximation missed the blue shoulder (Fig.~13). The water model, proton disorder, frequency-map scatter and polarizability assumptions also limit predictions of peak positions and linewidths, especially at low temperature. The source manuscript was inspected on the author side. Its PDF, electronic-structure data and trajectories were unavailable locally for independent verification.

\end{document}